\ifdefined\pdftexversion\pdfoutput=1\fi
\documentclass[11pt]{article}
\usepackage[utf8]{inputenc}
\usepackage[T1]{fontenc}
\usepackage[table]{xcolor}
\usepackage[margin=1in]{geometry}
\usepackage{amsmath,amssymb}
\usepackage{graphicx,booktabs,array,longtable}
\usepackage{float,placeins,wrapfig}
\usepackage{enumitem,acronym,microtype}
\PassOptionsToPackage{hyphens}{url}
\usepackage{xurl}
\usepackage[authoryear,sort&compress,round]{natbib}
\usepackage[colorlinks,pagebackref,linktoc=page,
            anchorcolor=red!70!black]{hyperref}
\usepackage{tikz,pgfplots}
\usetikzlibrary{arrows.meta,calc}
\pgfplotsset{compat=1.18}
\usepackage[nameinlink,capitalize]{cleveref}
\usepackage{autonum}

\crefname{equation}{}{}
\crefformat{section}{\S#2#1#3}
\crefformat{appendix}{\S#2#1#3}
\crefname{figure}{Figure}{Figures}
\Crefname{figure}{Figure}{Figures}
\numberwithin{equation}{section}

\DeclareFontFamily{U}{mathx}{}
\DeclareFontShape{U}{mathx}{m}{n}{<-> mathx10}{}
\DeclareSymbolFont{mathx}{U}{mathx}{m}{n}
\DeclareMathAccent{\widetilde}{0}{mathx}{"72}
\let\tilde\widetilde

\usepackage{style/paperstyle}
\acrodef{LLT}{Latent Lookahead Training}
\acrodef{EMA}{exponential moving average}
\newcommand{\method}{Foresighter}
\newcommand{\hrmtwo}{\ensuremath{\text{HRM}_{2}}}
\newcommand{\hrmshared}{\ensuremath{\text{HRM}^{\circlearrowleft}}}
\newcommand{\moeshared}{\ensuremath{\text{MoE}^{\circlearrowleft}}}
\newcommand{\qwenshared}{\ensuremath{\text{Qwen}^{\circlearrowleft}}}

\newif\ifshownotes
\shownotesfalse
\definecolor{notecolor}{HTML}{B03A2E}
\newcommand{\note}[2][]{%
  \ifshownotes
    {\color{notecolor}[\if\relax\detokenize{#1}\relax\else\textbf{#1:}~\fi#2]}%
  \else
    \ignorespaces
  \fi}

\NewDocumentCommand{\eqcallout}{O{pageaccent} O{0pt} m m}{%
  \tikz[baseline=(eqcsym.base)]{%
    \node[inner sep=0pt,outer sep=0pt] (eqcsym) {$#4$};
    \node[overlay,anchor=base,inner xsep=3pt,inner ysep=1.5pt,text height=6pt,text depth=1.5pt,
      rounded corners=1pt,fill=#1!10,font=\sffamily\footnotesize,text=#1!85!black]
      (eqclabel) at ([xshift=#2,yshift=20pt]eqcsym.base) {#3};
    \draw[overlay,-{Stealth[length=1.1mm]},#1!70,line width=.35pt]
      (eqclabel.south) -- ([yshift=1.5pt]eqcsym.north);
  }}

\NewDocumentCommand{\termhl}{O{pageaccent} m}{%
  \tikz[baseline=(hlsym.base)]{%
    \node[inner sep=0pt,outer sep=0pt,text height=.7em,text depth=.2em] (hlsym) {\phantom{#2}};
    \fill[overlay,#1!10,rounded corners=1pt]
      ([xshift=-1.5pt,yshift=-.6pt]hlsym.south west) rectangle ([xshift=1.5pt,yshift=.6pt]hlsym.north east);
    \node[inner sep=0pt,outer sep=0pt,anchor=base,text=#1!85!black] at (hlsym.base) {#2};
  }}

\graphicspath{{table/figures/plots/}{table/figures/}}

\title{Foresighter: Thinking Beyond the Next Token}
\papershorttitle{Foresighter}
\author{Zihan~Shao$^{1,*}$, Siyu~Chen$^{1,*}$, Xuyuan~Xiong$^{2}$,
Jianliang~He$^{1}$, Fengzhuo~Zhang$^{1}$, Zhuoran~Yang$^{1,\dagger}$}
\paperaffiliations{$^{1}$Yale University\qquad $^{2}$MMLab, The University of Hong Kong}
\papernote{$^{*}$Equal contribution: \paperemail{hansaziolla@gmail.com}, \paperemail{siyu.chen.sc3226@yale.edu}\\
$^{\dagger}$Corresponding author: \paperemail{zhuoran.yang@yale.edu}}
\hypersetup{pdfauthor={Zihan Shao, Siyu Chen, Xuyuan Xiong, Jianliang He, Fengzhuo Zhang, Zhuoran Yang}}
\paperlogos{\paperlogoitem{1.08cm}{logos/yale}\hspace{0.5cm}\paperlogoitem{0.68cm}{logos/hku_mmlab}}
\papermeta{Date}{December 28, 2026}
\papermeta{Code}{\url{https://github.com/ZihanShao/Foresighter}}

\begin{document}
\addtocontents{toc}{\protect\setcounter{tocdepth}{-1}}

\maketitle
\pagestyle{paper}

\begin{abstract}
Reusing a language model's layers lets us scale test-time compute without increasing its parameter count.
Looped Transformers spend this extra computation revisiting the current position, often retaining a separate key--value (KV) history for each pass.
We ask whether looking one token further ahead can help the model choose among plausible next tokens.
We introduce \method{}, which forms a soft draft of the next token.
We condition a second pass through the same backbone on this draft and train it to predict what follows, a natural extension of autoregressive pretraining.
The refiner uses this forecast twice, first to choose the next token and then to predict what follows the chosen token.
The foresight pass reuses the prefix KV and discards its temporary KV, avoiding a second backbone history.
With full-parameter supervised fine-tuning (SFT) of Qwen3.5-2B, \method{} improves mean accuracy on 22 tasks by \textbf{0.97 percentage points} over standard SFT and \textbf{1.48 points} over looping with shared KV.
The gains extend to dense and mixture-of-experts (MoE) pretraining.
At comparable estimated forward compute, our dense model comes within 0.09 points of direct looping with roughly half its persistent KV.
In Qwen and MoE, swapping forecasts between contexts lowers next-token accuracy, with a larger drop for the current forecast than for the previous one.
\end{abstract}

\begin{figure}[!h]
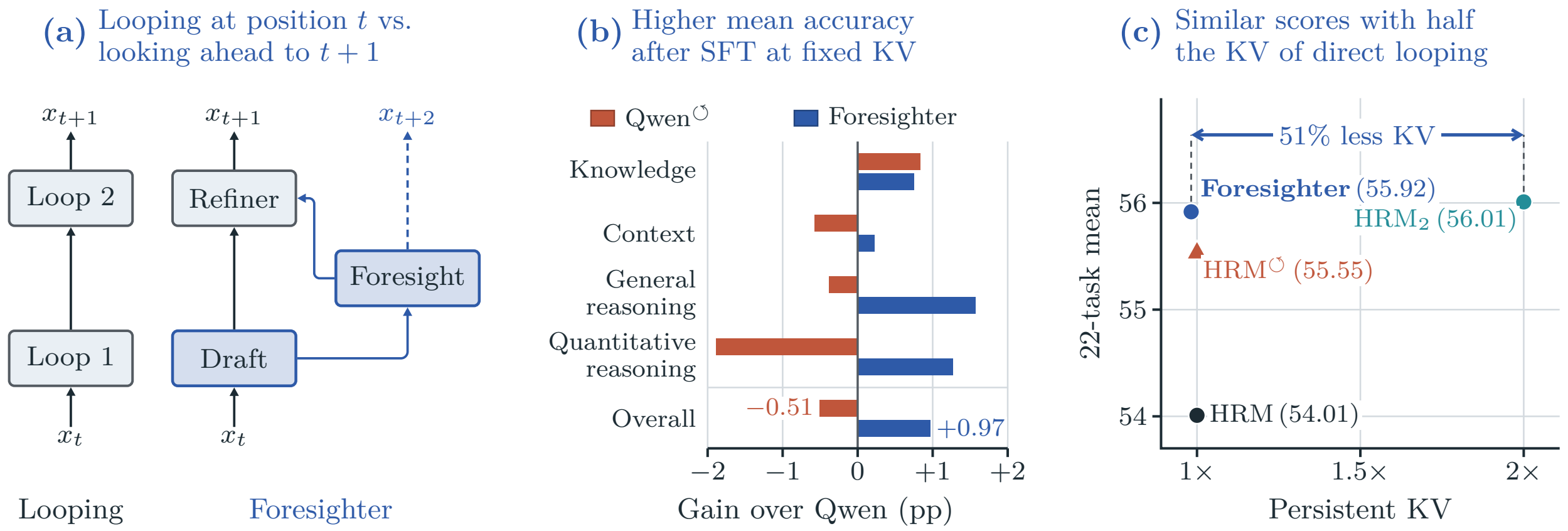

\centering
\begin{tikzpicture}[x=1pt,y=1pt,text=pageink,font=\fontsize{8.7}{10}\selectfont,
    every node/.style={inner sep=1pt},
    letter/.style={text=pageaccent,font=\bfseries\fontsize{9.6}{10.8}\selectfont,anchor=base west},
    title/.style={text=pageaccent,font=\fontsize{8.5}{9.9}\selectfont,align=left,anchor=south west},
    pass/.style={draw=framegray,fill=blockgray,rounded corners=1.6pt,line width=.75pt,
                 minimum height=16.5pt,minimum width=37pt,font=\fontsize{8.2}{9.4}\selectfont},
    shared/.style={pass,draw=pageaccent,fill=blockblue,line width=.85pt},
    flow/.style={draw=pageink,line width=.7pt,-{Triangle[length=2.6pt,width=2.6pt]}},
    gridline/.style={draw=gridgray,line width=.48pt},
    axis/.style={draw=pageink,line width=.75pt},
    tick/.style={font=\fontsize{8.0}{9.0}\selectfont},
    small/.style={font=\fontsize{7.55}{8.25}\selectfont},
    pointlabel/.style={small,fill=white,inner sep=.6pt},
    guide/.style={draw=framegray,line width=.55pt,dash pattern=on 1.8pt off 1.5pt},
    gap/.style={draw=pageaccent,line width=1pt,{Straight Barb[length=2.6pt,width=3.1pt]}-{Straight Barb[length=2.6pt,width=3.1pt]}}]
  \definecolor{framegray}{HTML}{545B62}
  \definecolor{blockgray}{HTML}{E9EFF4}
  \definecolor{blockblue}{HTML}{D5DEEE}
  \definecolor{gridgray}{HTML}{D4DADF}
  \definecolor{loopplot}{HTML}{C0563B}
  \definecolor{directplot}{HTML}{238D98}
  \colorlet{pagemuted}{pageink}
  \path[use as bounding box] (0,0) rectangle (468,162);
  \newcommand{\paneltitle}[3]{%
    \node[letter] at (#1,146) {#2};
    \node[title] at (#1+17,136) {\strut #3\strut};}
  \paneltitle{10}{(a)}{Looping at position $t$ vs.\\looking ahead to $t+1$}
  \paneltitle{170}{(b)}{Higher mean accuracy\\after SFT at fixed KV}
  \paneltitle{333}{(c)}{Similar scores with half\\the KV of direct looping}

  \foreach \x in {20,69}{
    \node[tick] (in\x) at (\x,27) {$x_t$};
    \node[tick] (out\x) at (\x,123) {$x_{t+1}$};}
  \node[pass] (one) at (20,51) {Loop 1};
  \node[pass] (two) at (20,99) {Loop 2};
  \draw[flow] (in20) -- (one);
  \draw[flow] (one) -- (two);
  \draw[flow] (two) -- (out20);
  \node[shared] (draft) at (69,51) {Draft};
  \node[pass] (refine) at (69,99) {Refiner};
  \node[shared,minimum width=43pt] (fore) at (121,75) {Foresight};
  \node[tick,text=pageaccent] (later) at (121,123) {$x_{t+2}$};
  \draw[flow] (in69) -- (draft);
  \draw[flow] (draft) -- (refine);
  \draw[flow] (refine) -- (out69);
  \draw[flow,pageaccent,rounded corners=2pt] (draft.east) -| (fore.south);
  \draw[flow,pageaccent,rounded corners=1.6pt] (fore.west) -- (93,75) |- (refine.east);
  \draw[flow,pageaccent,dash pattern=on 2.2pt off 1.5pt] (fore.north) -- (later.south);
  \node[anchor=base] at (20,3) {Looping};
  \node[anchor=base,text=pageaccent] at (95,3) {\method{}};

  \newcommand{\keybox}[4]{%
    \filldraw[fill=#3,draw=#3!75!black,line width=.45pt] (#1,#2-2.3) rectangle ++(7,4.6);
    \node[small,right] at (#1+9,#2) {#4};}
  \keybox{176}{123}{loopplot}{\qwenshared{}}
  \keybox{237}{123}{pageaccent}{\method{}}
  \begin{scope}[shift={(256,24)},x=22.5pt,y=1pt]
    \foreach \v in {-2,-1,0,1,2}{
      \draw[gridline] (\v,0) -- (\v,92);
      \draw[axis] (\v,0) -- ++(0,-2.6);
      \node[tick,below=3pt] at (\v,0) {$\ifnum\v>0 +\fi\v$};}
    \draw[gridline] (-2,18.25) -- (2,18.25);
    \newcommand{\sftgain}[4]{%
      \pgfmathsetmacro{\rowy}{83-18.5*#1}
      \node[small,anchor=east,align=right] at (-2.1,\rowy) {#2};
      \fill[loopplot] (0,\rowy+.6) rectangle (#3,\rowy+5.5);
      \fill[pageaccent] (0,\rowy-.6) rectangle (#4,\rowy-5.5);
      \ifnum#1=4
        \node[pointlabel,left=1pt,text=loopplot] at (#3,\rowy+3.05) {$#3$};
        \node[pointlabel,right=1pt,text=pageaccent] at (#4,\rowy-3.05) {$+#4$};
      \fi}
    \input{table/generated/teaser_sft}
    \draw[framegray,line width=.65pt] (0,0) -- (0,92);
    \draw[axis] (-2,0) -- (2,0);
    \node[anchor=base] at (-.56,-21) {Gain over Qwen (pp)};
  \end{scope}

  \begin{scope}[shift={(347,24)},x=98pt,y=32pt]
    \foreach \v in {54,55,56}{
      \draw[gridline] (0,\v-53.70) -- ++(1.22,0);
      \draw[axis] (0,\v-53.70) -- ++(-2.6pt,0);
      \node[tick,left=3pt] at (0,\v-53.70) {\v};}
    \foreach \v in {1,1.5,2}{
      \draw[gridline] (\v-.89,0) -- ++(0,105pt);
      \draw[axis] (\v-.89,0) -- ++(0,-2.6pt);
      \node[tick,below=3pt] at (\v-.89,0) {$\v\times$};}
    \draw[axis] (0,105pt) |- (1.22,0);
    \node[anchor=base] at (.61,-21pt) {Persistent KV};
    \node[rotate=90] at (-21.5pt,52.5pt) {22-task mean};
    \newcommand{\densepoint}[5]{%
      \pgfkeyssetvalue{/teaser/kv/#2}{#3}
      \coordinate (dense-#2) at (#3-.89,#4-53.70);
      \ifstrequal{#2}{loopplot}
        {\filldraw[fill=#2,draw=white,line width=.45pt] (dense-#2) ++(0,3.2pt) -- ++(3.1pt,-5.6pt) -- ++(-6.2pt,0) -- cycle;}
        {\filldraw[fill=#2,draw=white,line width=.45pt] (dense-#2) circle (2.5pt);}
      \node[pointlabel,text=#2,#5] at (dense-#2) {#1\,(\pgfmathprintnumber[fixed,precision=2]{#4})};}
    \input{table/generated/teaser_dense}
    \coordinate (full-kv) at (dense-directplot |- 0,94pt);
    \coordinate (ours-kv) at (dense-pageaccent |- 0,94pt);
    \draw[guide] ([yshift=3pt]dense-directplot) -- (full-kv)
       ([yshift=3pt]dense-pageaccent) -- (ours-kv);
    \pgfmathtruncatemacro{\kvsaving}{round(100*(1-\pgfkeysvalueof{/teaser/kv/pageaccent}/\pgfkeysvalueof{/teaser/kv/directplot}))}
    \draw[gap] (full-kv) -- node[tick,text=pageaccent,fill=white,inner sep=1.6pt] {$\kvsaving\%$ less KV} (ours-kv);
  \end{scope}
\end{tikzpicture}
\captionsetup{width=.92\linewidth,skip=3pt}
\caption{\textbf{Scaling test-time compute with \method{}.}
\textbf{(a)} Looping revisits position $t$. \method{} forecasts $x_{t+2}$ to help choose $x_{t+1}$.
\textbf{(b)} Bars show accuracy changes (pp) relative to standard Qwen SFT. Across 22 tasks, \method{} outperforms shared-KV looping ($\circlearrowleft$) by 1.48 points on average.
\textbf{(c)} After dense pretraining, \method{} comes within 0.09 points of four-cycle \hrmtwo{} on the 22-task mean using 51\% less persistent KV. Two-cycle HRM sets the $1\times$ baseline.}
\label{fig:teaser}
\end{figure}

\section{Introduction}
\label{sec:intro}

An autoregressive Transformer processes the observed tokens through a stack of layers to predict what comes next \citep{vaswani2017attention}.
One way to spend more computation on each prediction is to reuse these layers.
Looped Transformers, for example, apply the same layers repeatedly at the current position \citep{dehghani2019universal,geiping2025scaling,xiong2026truncate}.
Parallel approaches such as ParScale and Hidden Decoding process multiple representations of the input through a shared backbone \citep{chen2025parscale,wechat2026hidden}.

Even when the weights are shared, each pass produces new keys and values (KV).
If we retain a separate history for every pass, doubling the number of passes doubles the KV cache for the same prefix.
This limits how many sequences we can decode together \citep{kwon2023efficient}.
Recent architectures reduce this cost by sharing global KV across loops \citep{wu2025plt} or discarding the KV of temporary hidden tokens \citep{wu2025phd}.

Sharing the prefix KV leaves open what the model should compute on the extra pass.
When several tokens fit the same prefix, anticipating how the sequence might continue could help the model choose among them.
In ordinary autoregressive decoding, the model predicts what follows a token only after choosing it.
We~thus~ask,

\begin{center}
\itshape
Can we scale test-time compute by looking one token further ahead\\
and use that forecast to improve the next-token prediction?
\end{center}

Multi-token prediction (MTP) shows that supervising nearby future tokens can improve language modeling \citep{gloeckle2024better}.
Latent lookahead and local branch routing use possible continuations to inform the current decision \citep{noci2026lookahead,yin2026localbranch}.
We give the backbone a draft of the next token and ask it to predict what would follow.
This is a natural extension of the task the backbone learned during pretraining.

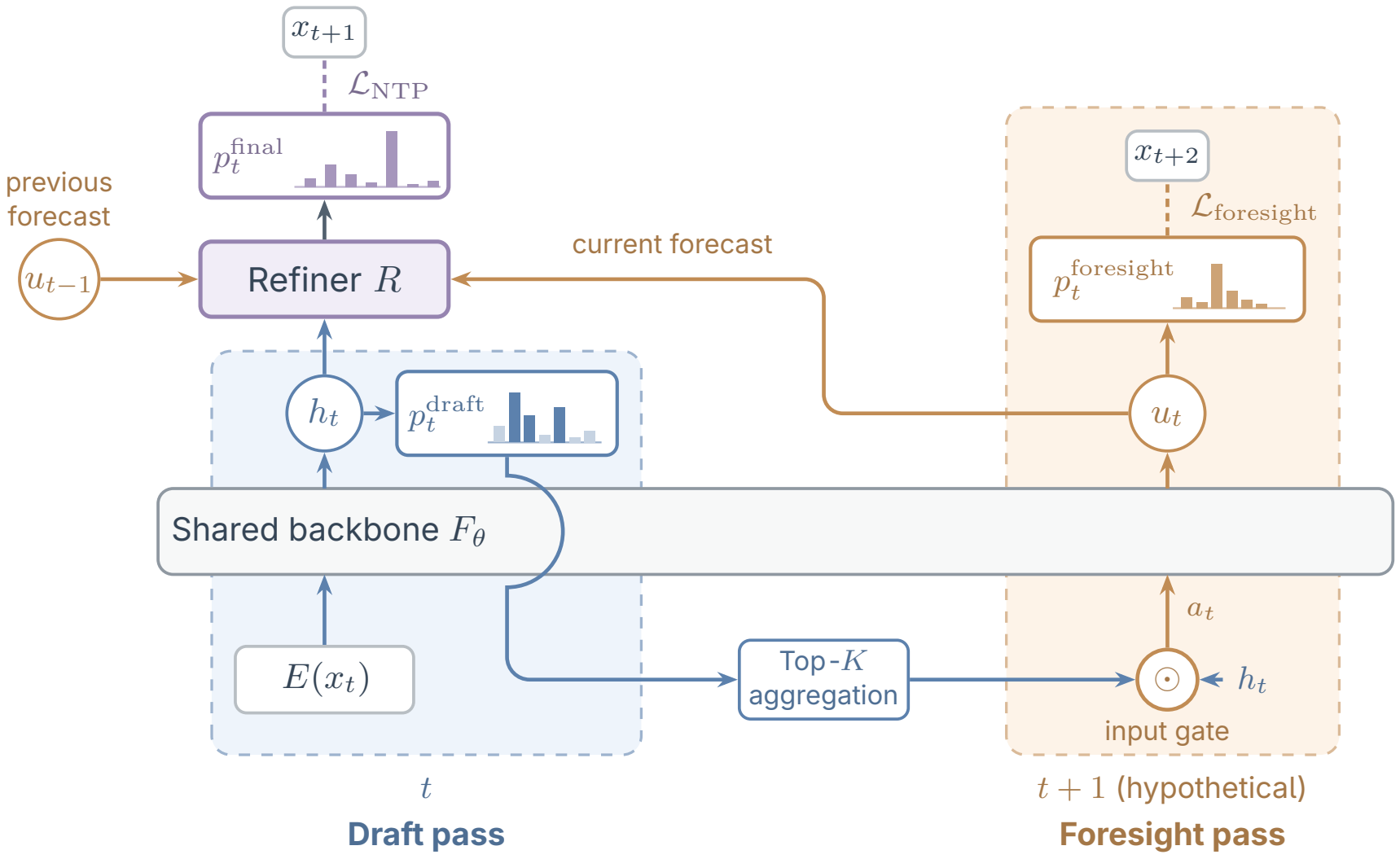
\begin{figure}[!htb]
\centering
\resizebox{.69\linewidth}{!}{%
\begin{tikzpicture}[
  x=1cm,y=1cm,text=laInk,
  font=\sffamily\fontsize{9.3}{11.2}\selectfont,
  card/.style={draw=laInk!35,fill=white,line width=.8pt,rounded corners=3pt,
    align=center,inner sep=3pt,minimum height=.62cm},
  input/.style={card,text width=1.45cm},
  main/.style={card,line width=1.1pt,minimum height=.7cm,text width=2.1cm,
    font=\sffamily\fontsize{9.8}{11.8}\selectfont},
  dist/.style={card,fill=white,line width=.9pt,minimum height=.78cm},
  op/.style={card,draw=#1,text=#1!85!black,small,inner sep=2.5pt,
    minimum width=1.55cm,minimum height=.70cm},
  state/.style={circle,draw=#1,text=#1!85!black,fill=white,line width=.8pt,
    minimum size=.70cm,inner sep=0pt,text height=1.6ex,text depth=.6ex},
  bar/.style={fill=laBlueLine!35,draw=none},
  topbar/.style={fill=laBlueLine,draw=none},
  flow/.style={-{Stealth[length=1.9mm]},draw=laInk,line width=1pt},
  mainflow/.style={flow,draw=laInk!85},
  prefixflow/.style={flow,draw=laBlueLine},
  foreflow/.style={flow,draw=laOrangeLine},
  note/.style={font=\sffamily\fontsize{8.6}{10.3}\selectfont,align=center},
  small/.style={note,font=\sffamily\fontsize{7.8}{9.2}\selectfont},
  heading/.style={font=\sffamily\bfseries\fontsize{9.3}{11.2}\selectfont,align=center},
  target/.style={card,note,inner sep=2pt,minimum height=.46cm},
  lossline/.style={draw=#1,line width=1pt,dash pattern=on 2.2pt off 1.6pt}
]

  \draw[draw=laBlueLine!60,fill=laBlue!60,dashed,line width=.7pt,rounded corners=5pt]
    (2.85,-.08) rectangle (6.85,3.68);

  \draw[draw=laOrangeLine!60,fill=laOrange!55,dashed,line width=.7pt,
    rounded corners=5pt] (10.25,-.08) rectangle (13.35,5.95);

  \draw[draw=laInk!55,fill=laInk!4,line width=.8pt,rounded corners=4pt]
    (2.35,1.6) rectangle (13.85,2.4);
  \node[font=\sffamily\fontsize{9.5}{11.5}\selectfont] at (3.95,2.0) {Shared backbone $F_\theta$};

  \node[input] (rootin) at (3.9,.62) {$E(x_t)$};
  \node[op=laBlueLine] (mixsum) at (8.55,.62) {Top-\kern-.12em$K$\\aggregation};
  \node[circle,draw=laOrangeLine,fill=white,line width=1pt,minimum size=.56cm,inner sep=0pt,
    text=laOrangeLine!85!black] (gate) at (11.75,.62) {$\odot$};
  \node[small,text=laOrangeLine!85!black] at (11.75,.12) {input gate};
  \node[note,text=laBlueLine!85!black] (htag) at (12.55,.62) {$h_t$};
  \draw[prefixflow] (mixsum.east) -- (gate.west);
  \draw[prefixflow] (htag.west) -- (gate.east);

  \node[state=laBlueLine] (h) at (3.9,3.1) {$h_t$};
  \node[state=laOrangeLine] (u) at (11.75,3.1) {$u_t$};

  \draw[prefixflow] (rootin.north) -- (3.9,1.6);
  \draw[prefixflow] (3.9,2.4) -- (h.south);
  \draw[foreflow] (gate.north) -- (11.75,1.6) node[midway,right=1pt,small,text=laOrangeLine!85!black] {$a_t$};
  \draw[foreflow] (11.75,2.4) -- (u.south);

  \node[dist,draw=laBlueLine,text width=1.84cm] (draft) at (5.6,3.1) {};
  \node[note,text=laBlueLine!85!black] at (5.05,3.1) {$p^{\mathrm{draft}}_t$};
  \draw[laBlueLine!60,line width=.5pt] (5.42,2.83) -- (6.48,2.83);
  \foreach \x/\h/\s in {5.48/.15/bar,5.62/.46/topbar,5.76/.25/topbar,5.90/.07/bar,
                        6.04/.33/topbar,6.18/.05/bar,6.32/.11/bar}
    \fill[\s] (\x,2.83) rectangle ++(.1,\h);
  \draw[prefixflow] (h.east) -- (draft.west);

  \node[dist,draw=laOrangeLine,text width=2.34cm] (fore) at (11.75,4.35) {};
  \node[note,text=laOrangeLine!85!black,anchor=west] at (10.555,4.35) {$p^{\mathrm{foresight}}_t$};
  \draw[laOrangeLine!60,line width=.5pt] (11.8,4.08) -- (12.85,4.08);
  \foreach \x/\h in {11.88/.10,12.02/.06,12.16/.41,12.30/.16,12.44/.08,12.58/.04}
    \fill[laOrangeLine!80] (\x,4.08) rectangle ++(.1,\h);
  \draw[foreflow] (u.north) -- (fore.south);
  \node[target] (yfore) at (11.75,5.5) {$x_{t+2}$};
  \draw[lossline=laOrangeLine] (fore.north) -- (yfore.south)
    node[midway,right=2pt,note,text=laOrangeLine!85!black] {$\mathcal L_{\mathrm{foresight}}$};

  \node[state=laOrangeLine] (previous) at (1.43,4.35) {$u_{t-1}$};
  \node[main,draw=laPurpleLine,fill=laPurple] (refine) at (3.9,4.35) {Refiner $R$};
  \node[dist,draw=laPurpleLine,line width=1.1pt,text width=2.1cm] (final) at (3.9,5.5) {};
  \node[target] (yfin) at (3.9,6.65) {$x_{t+1}$};
  \draw[lossline=laPurpleLine] (final.north) -- (yfin.south)
    node[midway,right=2pt,note,text=laPurpleLine!80!black] {$\mathcal L_{\mathrm{NTP}}$};
  \node[note,text=laPurpleLine!80!black] at (3.2,5.5) {$p^{\mathrm{final}}_t$};
  \draw[laPurpleLine!60,line width=.5pt] (3.62,5.21) -- (4.98,5.21);
  \foreach \x/\h in {3.72/.08,3.91/.21,4.10/.12,4.29/.04,4.48/.52,4.67/.03,4.86/.06}
    \fill[laPurpleLine!85] (\x,5.21) rectangle ++(.1,\h);
  \draw[prefixflow] (h.north) -- (refine.south);
  \draw[foreflow] (previous.east) -- (refine.west);
  \draw[mainflow] (refine.north) -- (final.south);

  \draw[prefixflow] (draft.south)
    -- (draft.south |- 0,2.52) arc[start angle=90,end angle=-90,radius=.52]
    [rounded corners=6pt] -- (draft.south |- mixsum.west) -- (mixsum.west);

  \draw[foreflow,rounded corners=5pt] (u.west) -- (8.55,3.1) -- (8.55,4.35) -- (refine.east);
  \node[small,text=laOrangeLine!85!black] at (7.14,4.68) {current forecast};
  \node[small,text=laOrangeLine!85!black] at (1.43,5.10) {previous\\forecast};

  \node[note,anchor=base,text=laBlueLine!85!black] at (4.85,-.48) {$t$};
  \node[note,anchor=base,text=laOrangeLine!85!black] at (11.8,-.48) {$t+1$ (hypothetical)};
  \node[heading,anchor=base,text=laBlueLine!85!black] at (4.85,-.92) {Draft pass};
  \node[heading,anchor=base,text=laOrangeLine!85!black] at (11.8,-.92) {Foresight pass};
\end{tikzpicture}%
}
\caption{\textbf{The \method{} architecture.}
The \termhl[laBlueLine]{draft pass} reads the prefix through $x_t$ and proposes candidates for $x_{t+1}$.
The input gate uses a weighted average of the top-$K$ candidate embeddings to select which features of $h_t$ enter the foresight input $a_t$.
The \termhl[laOrangeLine]{foresight pass} processes $a_t$ at the hypothetical position $t+1$ and learns to predict $x_{t+2}$.
The \termhl[laPurpleLine]{refiner} combines $h_t$ with the current and previous forecasts, $u_t$ and $u_{t-1}$, to predict $x_{t+1}$.
At the next step, the refiner reuses $u_t$ to predict $x_{t+2}$.
Dashed lines mark the training targets for the two predictions.}
\label{fig:method}
\end{figure}

\method{} makes two passes through a shared backbone (\Cref{fig:method}).
The \termhl[laBlueLine]{draft pass} predicts a distribution over the next token $x_{t+1}$.
We form a soft draft by averaging candidate embeddings according to their probabilities.
The draft selects which features of the prefix enter the \termhl[laOrangeLine]{foresight pass}, where the same backbone learns to predict $x_{t+2}$.
It reuses the draft pass's prefix KV and discards its own temporary KV.
The \termhl[laPurpleLine]{refiner} uses the forecast of $x_{t+2}$ to help choose $x_{t+1}$.
At the next step, $x_{t+2}$ becomes the target, so the refiner reuses the same forecast with $x_{t+1}$ now known.

We first compare foresight and looping by fine-tuning the same pretrained Qwen model.
Relative to standard supervised fine-tuning (SFT), \method{} raises mean accuracy across 22 tasks, while looping with shared KV lowers it (\Cref{fig:teaser}b).
The comparison changes when we pretrain dense HRM-Text \citep{wang2026hrmtext} and mixture-of-experts (MoE) models from scratch.
Shared-KV looping now improves on each baseline, and \method{} yields further gains.
Our dense model approaches the score of direct looping with roughly half its persistent KV (\Cref{fig:teaser}c).
To understand how the refiner uses each forecast, we swap forecasts between contexts after Qwen SFT and MoE pretraining.
In both models, swapping the current forecast reduces next-token accuracy more than swapping the previous one (\Cref{sec:foresight-analysis}).

Our contributions are as follows.
\begin{itemize}[leftmargin=1.6em,itemsep=2pt,topsep=3pt]
  \item \textbf{\method{} scales test-time compute within a fixed KV budget.}
  We introduce a foresight pass that reuses the backbone and prefix KV to predict what follows a draft. The refiner uses this forecast to improve the next-token prediction (\Cref{sec:method}).
  \item \textbf{\method{} improves mean accuracy after SFT.}
  On \mbox{Qwen3.5-2B}, the 22-task mean rises by 0.97 percentage points over standard SFT and 1.48 points over shared-KV looping.
  Both gains persist when we leave out any one task or domain (\Cref{sec:sft-results}).
  \item \textbf{The gains extend to dense and MoE pretraining.}
  Our dense model comes within 0.09 points of direct looping with 49\% of its persistent KV at comparable estimated forward FLOPs.
  Our MoE model lowers perplexity in every domain relative to a single pass (\Cref{sec:hrm-results,sec:moe-results}).
\end{itemize}

\section{Related Work}
\label{sec:related}

\paragraph{Looped and parallel computation.}
Looped Transformers increase computation per token by repeatedly applying shared layers \citep{dehghani2019universal,geiping2025scaling,zhu2025ouro,xiong2026truncate}, while HRM and HRM-Text organize this computation through coupled low- and high-level updates \citep{wang2025hierarchical,wang2026hrmtext}.
ParScale uses learned KV prefixes to distinguish parallel representations of the same input \citep{chen2025parscale}.
Hidden Decoding interleaves token copies to increase computation along the sequence \citep{wechat2026hidden,wechat2026hiddenatscale}.
Recent work also introduces recurrence into pretrained models \citep{bae2025relaxed,mcleish2025teaching}.
Our SFT study compares two ways of reusing a pretrained backbone. One revisits the current position, while the other predicts what follows a proposed token.

\paragraph{KV-efficient architectures.}
Architectures can reduce KV storage by shrinking individual caches or sharing them across layers and passes.
GQA and MLA reduce per-layer KV \citep{ainslie2023gqa,deepseekai2024deepseekv2}, while YOCO and Universal~YOCO share KV across layers \citep{sun2024yoco,sun2026universalyoco}.
For repeated passes, PLT and LPT retain shared global KV together with short pass-specific windows \citep{wu2025plt,monea2026sharedmemory}.
MELT and Looped Latent Attention gate or compress recurrent caches \citep{conchello2026melt,oneill2026looped}, and PHD discards hidden-copy KV after local attention \citep{wu2025phd}.
In \method{}, both passes attend to the same prefix KV.
We discard the temporary KV after refinement and keep just the foresight state for the next step.

\paragraph{Continuous latent computation.}
Continuous inputs preserve information that would be lost when selecting a single token.
Coconut feeds hidden states back into the model as input \citep{hao2024coconut}.
Soft Thinking and PonderLM use probability-weighted token embeddings \citep{zhang2025softthinking,zeng2025ponderlm}, and CIPHER uses embedding expectations for communication between models \citep{pham2024cipher}.
Attention Latent Feedback (ALF) uses attention over depth to reuse previous-token representations \citep{xiong2026alf}.
Latent coprocessors read a frozen model's KV cache and augment it with learned latent embeddings to improve subsequent decoding \citep{liu2024deliberation}.
The Full-bandwidth Transformer combines hidden-state feedback with the observed token embedding through a learned gate \citep{wang2026fullbandwidth}.
We adapt this gate to let a soft draft select which features of the observed prefix enter the foresight pass.

\paragraph{Future prediction and lookahead.}
MTP predicts future tokens with independent heads \citep{gloeckle2024better} or chained modules \citep{deepseekai2024deepseekv3}.
MuToR uses future-token registers that are removed at inference \citep{gerontopoulos2025registers}.
LoopMTP extends MTP to looped Transformers by aligning later loop states with the embeddings of tokens further ahead \citep{shomali2026loopmtp}.
A learned gate combines the states across loops to predict the next token.
Quiet-STaR learns tokenwise rationales from how well they help predict subsequent text \citep{zelikman2024quietstar}.
LaLoR uses MTP registers to construct a latent future, then lets the current token attend to it within a single pass \citep{mehra2026lalor}.
Local Branch Routing evaluates candidate futures in a local tree and learns a router to choose the next token \citep{yin2026localbranch}.
\acf{LLT} recursively generates future latents and uses bidirectional attention within each latent thought to refine earlier predictions \citep{noci2026lookahead}.
In \method{}, the shared backbone predicts one token beyond a soft draft.
The refiner uses the same forecast at two consecutive decoding steps, before and after the model chooses the next token.

\section{Method}
\label{sec:method}\nopagebreak

\subsection{\method{}}
\label{sec:cycles}

\paragraph{Predicting the nearby future.}
We aim to scale test-time compute by looking one step into the future.
Our intuition is that exploring possible continuations can help the model choose among plausible next tokens \citep{gloeckle2024better,noci2026lookahead}.
Such lookahead naturally extends an autoregressive backbone's ability to predict what follows a token.

As shown in \Cref{fig:method}, \method{} makes two passes through a shared backbone $F_\theta$, followed by refinement.
The \termhl[laBlueLine]{draft pass} processes the observed token $x_t$ in context and produces the draft state $h_t$ and a distribution over $x_{t+1}$.
The \termhl[laOrangeLine]{foresight pass} uses this distribution to look ahead from the hypothetical position $t+1$.
We train its output state $u_t$ to predict $x_{t+2}$.
The \termhl[laPurpleLine]{refiner} $R$ combines $h_t$ with the current forecast $u_t$ and the previous forecast $u_{t-1}$ to predict $x_{t+1}$.
\begingroup
\addtolength{\abovedisplayskip}{14pt}%
\addtolength{\abovedisplayshortskip}{14pt}%
\begin{equation}
h_t=\eqcallout[laBlueLine]{draft pass}{F_\theta}\bigl(E(x_t)\bigr),\qquad
u_t=\eqcallout[laOrangeLine]{foresight pass}{F_\theta}(a_t),\qquad
p^{\mathrm{final}}_t=\operatorname{softmax}\bigl(W_{\mathrm{lm}}\,\eqcallout[laPurpleLine]{refiner}{R}(h_t,u_t,u_{t-1})\bigr).
\label{eq:foresight-overview}
\end{equation}
\endgroup
Here $E$ is the token embedding, $W_{\mathrm{lm}}$ is the shared output head, and $a_t$ is the foresight input.
We index forecasts by step, so $u_{t-1}$ anticipates $x_{t+1}$ from a draft of $x_t$.

\paragraph{\textcolor{laBlueLine}{Draft pass.}}
As in standard next-token prediction, we run the backbone on the observed prefix and apply the shared output head to the hidden state at position $t$.
\begin{equation}
h_t=F_\theta\bigl(E(x_t)\bigr),\qquad
p^{\mathrm{draft}}_t=\operatorname{softmax}(W_{\mathrm{lm}}h_t).
\label{eq:draft-pass}
\end{equation}
We use $h_t$ and the draft probabilities to form the foresight input $a_t$.

\paragraph{\textcolor{laOrangeLine}{Foresight pass.}}
To keep several possible continuations open, we represent the draft as a soft mixture of candidate token embeddings \citep{mihaylova2019scheduled,zeng2025ponderlm,fu2026discoloop}.
Let $S_t$ denote the $K$ candidates selected by \emph{Top-$K$ aggregation}.
Weighting their embeddings by the renormalized draft probabilities gives
\begin{equation}
e_t=\frac{\sum_{v\in S_t}p^{\mathrm{draft}}_t(v)E(v)}{\sum_{v\in S_t}p^{\mathrm{draft}}_t(v)}.
\label{eq:draft-embedding}
\end{equation}
The mixture represents all $K$ candidates in a single vector \citep{zhang2025softthinking,gozeten2025cot2} and remains differentiable with respect to their probabilities \citep{goyal2017differentiable}.
\Cref{app:setup} describes the selection rule for each backbone.

The \emph{input gate} then uses $e_t$ to modulate a projection of $h_t$, following the Full-bandwidth Transformer \citep{wang2026fullbandwidth}.
The projection carries contextual information from the draft pass.
Both the identities of the candidates and their weights affect how the gate scales each feature.
\begin{equation}
a_t=(W_a h_t)\odot\sigma(W_e e_t),\qquad u_t=F_\theta(a_t).
\label{eq:foresight-input}
\end{equation}
Here $W_a$ and $W_e$ are learned projections, $\sigma$ is the sigmoid, and $\odot$ denotes elementwise multiplication.
The shared backbone processes $a_t$ at the hypothetical position $t+1$, yielding the foresight state $u_t$.
Its readout $p^{\mathrm{foresight}}_t=\operatorname{softmax}(W_{\mathrm{lm}}u_t)$ is trained to anticipate $x_{t+2}$.

\paragraph{\textcolor{laPurpleLine}{Refinement.}}
The refiner brings $u_t$ back to position $t$ to help choose $x_{t+1}$.
A featurewise gate $G_t$ selects how much of each projected foresight feature to add to $h_t$ \citep{alayrac2022flamingo,cho2014gru,srivastava2015highway}.
A short stack of causal Transformer layers then processes the fused states $\tilde h_{1:T}$ to produce $r_{1:T}$.
\begin{align}
G_t&=\sigma\bigl(W_g[\operatorname{RMSNorm}(h_t);\operatorname{RMSNorm}(u_t)]+b_g\bigr),
\label{eq:fusion-gate}\\
\tilde h_t&=h_t+G_t\odot W_u\operatorname{RMSNorm}(u_t),
\label{eq:gated-fusion}\\
r_{1:T}&=\operatorname{Transformer}(\tilde h_{1:T}).
\label{eq:causal-refinement}
\end{align}
Separate state normalization follows DeepSeek-V3's MTP modules \citep{deepseekai2024deepseekv3}.

We can now revisit the earlier forecast $u_{t-1}$ in light of the token $x_t$ that actually followed the prefix.
We combine $u_{t-1}$ with the observed embedding $E(x_t)$ and the refined state $r_t$ through a form of latent feedback \citep{xiong2026alf}.
With a SwiGLU residual \citep{shazeer2020glu} and learned projections $W_1,W_2,W_o$, the final hidden state is
\begin{equation}
R(h_t,u_t,u_{t-1})=r_t+W_o\bigl(\operatorname{SiLU}(W_1s_t)\odot(W_2s_t)\bigr),
\label{eq:previous-state}
\end{equation}
where $s_t=[\operatorname{RMSNorm}(r_t);\operatorname{RMSNorm}(u_{t-1});\operatorname{RMSNorm}(E(x_t))]$ concatenates the normalized inputs.
\Cref{app:setup} specifies the normalizers, initialization and boundary handling for this update.
Finally, the shared output head and softmax yield $p^{\mathrm{final}}_t$, from which we predict the next token $x_{t+1}$.
\FloatBarrier

\subsection{Attention with a shared KV cache}
\label{sec:kv}

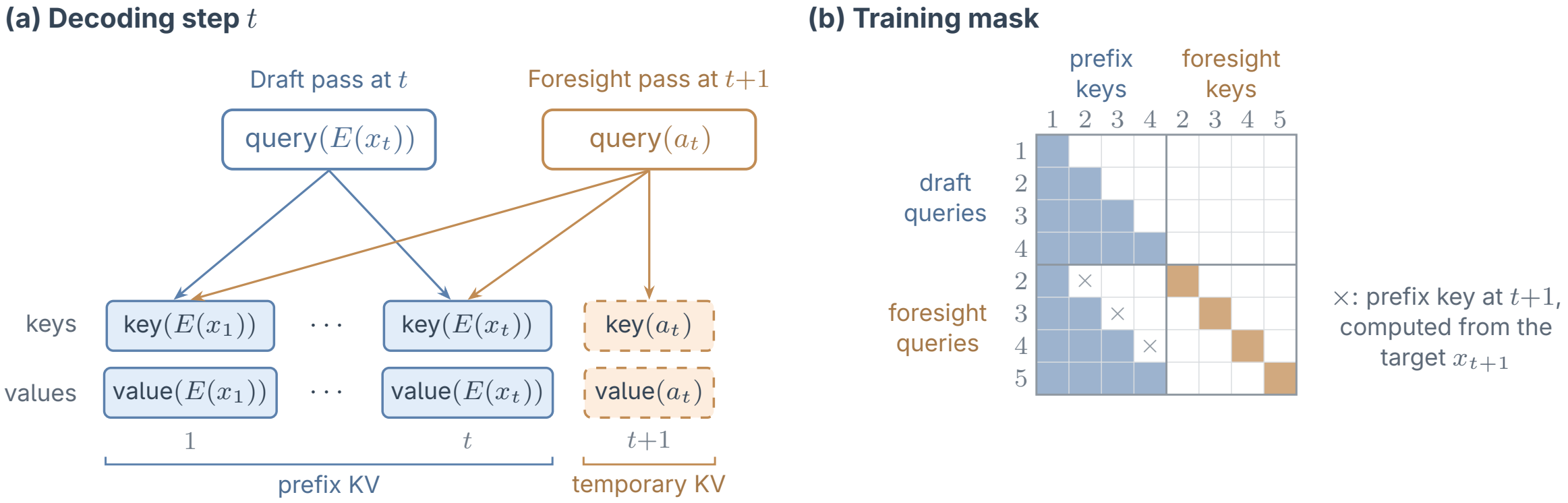
\begin{figure}[!htbp]
\centering
\resizebox{.94\linewidth}{!}{%
\begin{tikzpicture}[
  x=1cm,y=1cm,text=laInk,
  font=\sffamily\fontsize{8.6}{10.3}\selectfont,
  kv/.style={draw=laBlueLine,fill=laBlue,line width=.7pt,rounded corners=2pt,
    minimum width=1.75cm,minimum height=.52cm,inner ysep=1pt,inner xsep=2.5pt,
    font=\sffamily\fontsize{7.8}{9.2}\selectfont},
  tmp/.style={kv,draw=laOrangeLine,fill=laOrange!80,dashed,minimum width=1.35cm},
  pass/.style={draw=#1,fill=white,line width=.8pt,rounded corners=3pt,align=center,
    inner sep=2.5pt,minimum height=.62cm,text width=2.05cm},
  attn/.style={draw=#1,line width=.65pt,-{Stealth[length=1.5mm]}},
  note/.style={font=\sffamily\fontsize{7.8}{9.2}\selectfont,align=center},
  poslabel/.style={font=\sffamily\fontsize{7.6}{9}\selectfont,text=laInk!70,inner sep=1pt},
  heading/.style={font=\sffamily\bfseries\fontsize{9}{11}\selectfont,anchor=west,inner sep=0pt},
  bracket/.style={draw=#1,line width=.6pt}
]
  \node[heading] at (0,4.2) {(a) Decoding step $t$};
  \node[note,anchor=east,text=laInk!80] at (.9,1.0) {keys};
  \node[note,anchor=east,text=laInk!80] at (.9,.3) {values};
  \foreach \n/\x/\inp in {1/1.95/E(x_1),t/4.85/E(x_t)}{
    \node[kv] (k\n) at (\x,1.0) {key$(\inp)$};
    \node[kv] (v\n) at (\x,.3) {value$(\inp)$};
  }
  \node at (3.4,1.0) {$\cdots$};
  \node at (3.4,.3) {$\cdots$};
  \node[tmp] (ka) at (6.75,1.0) {key$(a_t)$};
  \node[tmp] (va) at (6.75,.3) {value$(a_t)$};
  \foreach \c/\p in {k1/1,kt/t,ka/t{+}1}
    \node[poslabel] at (\c |- 0,-.2) {$\p$};

  \draw[bracket=laBlueLine] (k1.west |- 0,-.37) -- (k1.west |- 0,-.45) -- (kt.east |- 0,-.45) -- (kt.east |- 0,-.37);
  \node[note,text=laBlueLine!85!black] at ($(k1.west |- 0,-.68)!.5!(kt.east |- 0,-.68)$) {prefix KV};
  \draw[bracket=laOrangeLine] (ka.west |- 0,-.37) -- (ka.west |- 0,-.45) -- (ka.east |- 0,-.45) -- (ka.east |- 0,-.37);
  \node[note,text=laOrangeLine!85!black] at (ka |- 0,-.68) {temporary KV};

  \node[pass=laBlueLine,text=laBlueLine!85!black] (dq) at (3.4,2.95) {query$(E(x_t))$};
  \node[pass=laOrangeLine,text=laOrangeLine!85!black] (fq) at (6.75,2.95) {query$(a_t)$};
  \node[note,anchor=south,text=laBlueLine!85!black] at ([yshift=1pt]dq.north) {Draft pass at $t$};
  \node[note,anchor=south,text=laOrangeLine!85!black] at ([yshift=1pt]fq.north) {Foresight pass at $t{+}1$};
  \foreach \c in {k1,kt}
    \draw[attn=laBlueLine] (dq.south) -- ([xshift=-5pt]\c.north);
  \foreach \c in {k1,kt,ka}
    \draw[attn=laOrangeLine] (fq.south) -- (\c.north);

  \def\s{.34}
  \def\X{10.8}
  \def\Y{3.0}
  \node[heading] at (8.4,4.2) {(b) Training mask};
  \foreach \r in {0,...,3}
    \foreach \c in {0,...,\r}
      \fill[laBlueLine!60] (\X+\c*\s,\Y-\r*\s-\s) rectangle ++(\s,\s);
  \foreach \i in {1,...,4}{
    \pgfmathtruncatemacro{\r}{3+\i}
    \pgfmathtruncatemacro{\last}{\i-1}
    \foreach \c in {0,...,\last}
      \fill[laBlueLine!60] (\X+\c*\s,\Y-\r*\s-\s) rectangle ++(\s,\s);
    \fill[laOrangeLine!75] (\X+\r*\s,\Y-\r*\s-\s) rectangle ++(\s,\s);
  }
  \foreach \i in {1,...,3}{
    \pgfmathtruncatemacro{\r}{3+\i}
    \node[inner sep=0pt,font=\fontsize{7}{7}\selectfont,text=laInk!55]
      at (\X+\i*\s+.5*\s,\Y-\r*\s-.5*\s) {$\times$};
  }
  \draw[laInk!18,line width=.3pt,step=\s,shift={(\X,\Y-8*\s)}] (0,0) grid (8*\s,8*\s);
  \draw[laInk!55,line width=.6pt] (\X,\Y-8*\s) rectangle (\X+8*\s,\Y);
  \draw[laInk!55,line width=.6pt] (\X+4*\s,\Y-8*\s) -- (\X+4*\s,\Y);
  \draw[laInk!55,line width=.6pt] (\X,\Y-4*\s) -- (\X+8*\s,\Y-4*\s);

  \node[note,text=laBlueLine!85!black] at (\X+2*\s,\Y+.62) {prefix\\keys};
  \node[note,text=laOrangeLine!85!black] at (\X+6*\s,\Y+.62) {foresight\\keys};
  \foreach \c/\p in {0/1,1/2,2/3,3/4,4/2,5/3,6/4,7/5}
    \node[poslabel] at (\X+\c*\s+.5*\s,\Y+.16) {$\p$};
  \node[note,anchor=east,text=laBlueLine!85!black] at (\X-.38,\Y-2*\s) {draft\\queries};
  \node[note,anchor=east,text=laOrangeLine!85!black] at (\X-.38,\Y-6*\s) {foresight\\queries};
  \foreach \r/\p in {0/1,1/2,2/3,3/4,4/2,5/3,6/4,7/5}
    \node[poslabel] at (\X-.16,\Y-\r*\s-.5*\s) {$\p$};
  \node[note,anchor=west,text=laInk!80] at (\X+8*\s+.22,\Y-6*\s)
    {$\times$: prefix key at $t{+}1$,\\computed from the\\target $x_{t+1}$};
\end{tikzpicture}%
}
\caption{\textbf{Attention with a shared KV cache.}
\textbf{(a)} Only the \termhl[laBlueLine]{draft pass} writes to the backbone's persistent KV cache, appending the key and value of $x_t$ at each layer.
The \termhl[laOrangeLine]{foresight pass} attends to that prefix and its own temporary key at the hypothetical position $t+1$.
\textbf{(b)} The training mask applies both rules in parallel at four positions.
Filled cells mark visible keys. Crosses mark the next observed token, which would reveal the target.}
\label{fig:attention}
\end{figure}
Both passes read the same per-layer KV cache, but only the draft pass writes to it (\Cref{fig:attention}a).
At decoding step $t$, the draft pass processes $E(x_t)$.
In each layer its query attends to the cached prefix and its own key, and the layer appends the key and value of $x_t$ to the cache.
The foresight pass then processes $a_t$ at the hypothetical position $t+1$.
Its query attends to the prefix through $x_t$ and to its own temporary key.
After refinement we discard the temporary KV and keep the forecast $u_t$ for the next step.
The next draft pass reads the embedding of the chosen token $x_{t+1}$ and appends its KV to the cache.

During training, we apply these rules to all positions in parallel (\Cref{fig:attention}b).
Draft queries use the standard causal mask.
The foresight query at step $t$ sees the prefix keys at positions $1,\dots,t$ and its own key.
We mask all other foresight keys and all later prefix keys, including the one at $t+1$ that would reveal the target $x_{t+1}$.
Each foresight query thus sees exactly the context it would see during decoding.
For previous-state reuse, we shift the resulting sequence of forecasts by one position.
The refiner can then use $u_{t-1}$ at each position $t$ without processing positions sequentially.

Sharing the prefix cache lets us add foresight computation without retaining another backbone history.
A refiner that reuses backbone layers can read the same cache.
A separate refinement stack maintains its own causal KV history (\Cref{app:setup}).
\Cref{app:kv} gives the persistent KV counts for each model.

\subsection{Training}
\label{sec:training}

We train the refiner to predict $x_{t+1}$ with the next-token prediction (NTP) loss $\mathcal L_{\mathrm{NTP}}$.
To teach the backbone to anticipate what follows its draft, we also supervise the prediction of $x_{t+2}$ from $u_t$ with the foresight loss $\mathcal L_{\mathrm{foresight}}$ (\Cref{fig:method}).
We average each cross-entropy loss over its valid targets and minimize
\begin{equation}
\mathcal L=\mathcal L_{\mathrm{NTP}}
+\lambda_{\mathrm{foresight}}\mathcal L_{\mathrm{foresight}},
\qquad \lambda_{\mathrm{foresight}}=0.2.
\label{eq:loss}
\end{equation}
Gradients from $\mathcal L_{\mathrm{NTP}}$ flow through the refiner and both backbone passes, reaching the draft through the foresight input.
We examine direct supervision of the draft in \Cref{sec:supervision-ablation}.
\FloatBarrier

\section{Experiments}
\label{sec:results}

\subsection{Experimental setup}
\label{sec:setup}

\paragraph{Models and baselines.}
\label{sec:hrm-setup}
For each backbone, we compare \textbf{\method{}} with the standard model and a looping variant that reuses the same prefix memory across passes.
For supervised fine-tuning (SFT), \textbf{Qwen} denotes Qwen3.5-2B-Base \citep{qwenteam2026qwen35} after standard full-parameter fine-tuning.
\textbf{\boldmath\qwenshared{}} runs the same backbone twice, with the second pass reading the first pass's prefix memory.
Throughout, the circular arrow denotes shared prefix memory.
Our dense baseline, HRM-Text (\textbf{HRM}) \citep{wang2026hrmtext}, runs two cycles.
Each cycle consists of three low-level updates followed by one high-level update.
\textbf{\boldmath\hrmtwo{}} runs four cycles with separate KV histories.
In HRM with shared KV (\textbf{\boldmath\hrmshared{}}), the last two cycles read the histories of the first two \citep{monea2026sharedmemory}.
For \method{}, we apply a three-layer refiner twice with tied weights.
To keep all four dense models near 1.21B parameters and match the four-cycle controls closely in estimated forward compute, we reduce the backbone width from 1,536 to 1,440.
For MoE pretraining, we use a single-pass Transformer (\textbf{MoE}) and its two-pass counterpart (\textbf{\boldmath\moeshared{}}).
In Qwen and MoE, the refiner reuses three backbone layers and their prefix memory (\Cref{app:setup}).
We compare persistent KV at the same batch size, prefix length and precision (\Cref{app:kv}).

\paragraph{Training and evaluation.}
All three Qwen variants undergo full-parameter fine-tuning on the same 6B-token mixture of plain text and instruction-tuning data (roughly 7:3 by input tokens).
We train the dense models on 59.7B input tokens from the released HRM-Text instruction--response mixture, with supervision on responses only.
HRM uses truncated backpropagation, while \hrmtwo{}, \hrmshared{} and \method{} use full backpropagation.
For MoE pretraining, we draw 47.9B tokens from a filtered 300B-token subset of Dolma~3 Mix~\citep{teamolmo2025olmo3}.
We preserve source proportions and select web documents from the two highest quality bins within each topic.
All three studies cover the same 22 benchmarks in knowledge, contextual understanding, general reasoning and quantitative reasoning.
We report generated-answer accuracy for Qwen, accuracy or F1 for HRM-Text, and reference-continuation perplexity for MoE.
We also evaluate the dense models on the eight-task HRM-Text Suite.
In \Cref{sec:foresight-analysis}, we examine individual token predictions on the Qwen and MoE validation sets.
\Cref{app:setup,app:evaluation} give the training and evaluation details.

\subsection{Supervised fine-tuning}
\label{sec:sft-results}

As model size grows, it becomes increasingly costly to pretrain a new backbone for each architecture.
We therefore test whether an existing language model can learn to use foresight during SFT alone.
Starting from Qwen3.5-2B-Base, we share its 24-layer text backbone, embedding, and output head across the two passes.
The refiner reuses three backbone layers.
The added projections, gates, and residual update increase the parameter count from 1.882B to 1.906B.

Qwen combines six full-attention layers with 18 recurrent layers.
Processing a draft can therefore change both the KV cache and the recurrent state.
The foresight pass reads both forms of memory, but we discard its updates so that only observed tokens advance the backbone's memory (\Cref{app:qwen-setup}).

\sidefloat{figure}{.50\linewidth}{\centering
\includegraphics[width=\linewidth]{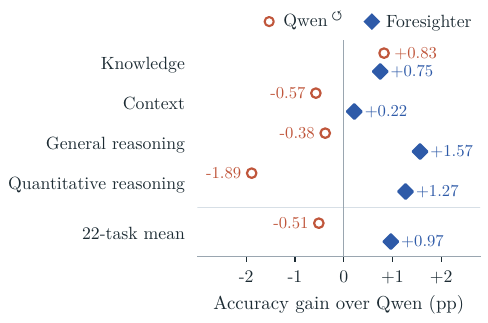}
\captionof{figure}{\textbf{Downstream gains after SFT.}
Accuracy changes are in percentage points relative to Qwen.
All three models retain six attention KV banks. \Cref{tab:qwen-full} gives per-task scores.}
\label{fig:sft-gains}
}
\method{} improves mean accuracy on 22 tasks by 0.97 percentage points over Qwen and 1.48 points over \qwenshared{} (\Cref{fig:sft-gains}).
The lead over both baselines persists when we omit any one task or domain (\Cref{tab:qwen-robustness}).
All four domain means improve over Qwen.
The gains in general reasoning and contextual understanding come from HellaSwag and \mbox{LAMBADA}, respectively.

The two approaches make similar gains in knowledge recall.
They differ most in quantitative reasoning, where \method{} gains 1.27 points over Qwen and \qwenshared{} falls 1.89 points below it.
\method{} leads \qwenshared{} on six of the seven tasks, including arithmetic word problems in GSM8K and more advanced problems in MATH and MATH500 (\Cref{tab:qwen-full}).
\finishsidefloat

Pretraining may help explain why the two approaches differ.
Looping asks the backbone to process its own output again at the current position.
The foresight pass moves to the next position with a draft in place of the token the backbone would normally observe.
The backbone can then draw on its pretraining to predict how the sequence might continue.
For instance, several next steps in a calculation may look plausible in isolation.
Anticipating where a proposed step leads could help the model decide whether to take it.

These gains show that SFT can teach a pretrained model to use an extra pass within its original attention KV budget.
To trace how Qwen uses the earlier forecast as fine-tuning progresses, we swap it between contexts ending in the same token.
The drop in next-token accuracy is larger at the end of SFT than halfway through training (\Cref{sec:swaps}).

\FloatBarrier
\subsection{Dense pretraining}
\label{sec:hrm-results}

In the Qwen study, we introduce both looping and foresight during fine-tuning.
To see how the comparison changes when models learn to reuse layers from the outset, we pretrain dense HRM-Text models from scratch under two KV budgets.

\begin{table}[!htbp]
\centering
\caption{\textbf{Dense pretraining within HRM's KV budget.} \method{} outperforms \hrmshared{} on both suites at comparable estimated forward compute. We average accuracy or F1 across tasks and report FLOPs per token at a 4,096-token prefix. Persistent KV is relative to HRM (\Cref{app:kv}).}
\label{tab:hrm-main}
\small
\renewcommand{\arraystretch}{1.08}
\setlength{\tabcolsep}{0pt}
\begin{tabular}{@{}>{\raggedright\arraybackslash}p{.29\linewidth}*{3}{>{\raggedleft\arraybackslash}p{.19\linewidth}}@{}}
\toprule
\tablehead{Task or group} & \tablehead{HRM} & \tablehead{\hrmshared{}} & \tablehead{\method{}} \\
\midrule
\multicolumn{4}{@{}l}{\textcolor{laBlueLine}{\tablegroup{22-task domain means}}} \\
Knowledge recall (7) & 40.95 & 41.36 & \textbf{41.60} \\
Contextual understanding (4) & 59.18 & 60.90 & \textbf{61.87} \\
General reasoning (4) & 41.25 & 43.69 & \textbf{44.57} \\
Quantitative reasoning (7) & 71.41 & \textbf{73.45} & 73.32 \\
\rowcolor{laBlue}\tablegroup{22-task mean} & 54.01 & 55.55 & \textbf{55.92} \\
\midrule\tablegroup{HRM-Text Suite} & 64.67 & 66.64 & \textbf{67.07} \\
\midrule
\multicolumn{4}{@{}l}{\textcolor{pagemuted}{\tablegroup{Model resources}}} \\
Parameters (B) & 1.213 & 1.213 & 1.209 \\
Forward FLOPs/token (G) & 11.10 & 22.00 & 20.97 \\
Persistent KV ratio & 1.000 & 1.000 & \textbf{0.982} \\
\bottomrule
\end{tabular}
\end{table}

Here shared-KV looping raises the 22-task mean over HRM, and \method{} improves further at comparable estimated forward compute (\Cref{tab:hrm-main}).
\method{} outperforms HRM on 18 of 22 tasks and raises all four domain means.
It leads \hrmshared{} in three domains and scores similarly in quantitative reasoning.
The HRM-Text Suite ranks the three models in the same order.

Giving each of the four cycles in \hrmtwo{} its own history doubles the persistent KV of the two-cycle baseline.
At comparable estimated forward compute, \method{} comes within 0.09 points of \hrmtwo{} on the 22-task mean with roughly half its persistent KV (\Cref{fig:teaser}c).
It leads by 1.03 points in general reasoning and trails by less than 0.6 points in each of the other three domains.

The largest gains over HRM and \hrmshared{} come in contextual understanding and general reasoning.
In reading comprehension and text completion, several answers may fit the immediate context yet imply different continuations.
Anticipating what follows a draft may help the refiner distinguish among these alternatives.

\begin{figure}[H]
\centering
\includegraphics[width=\linewidth]{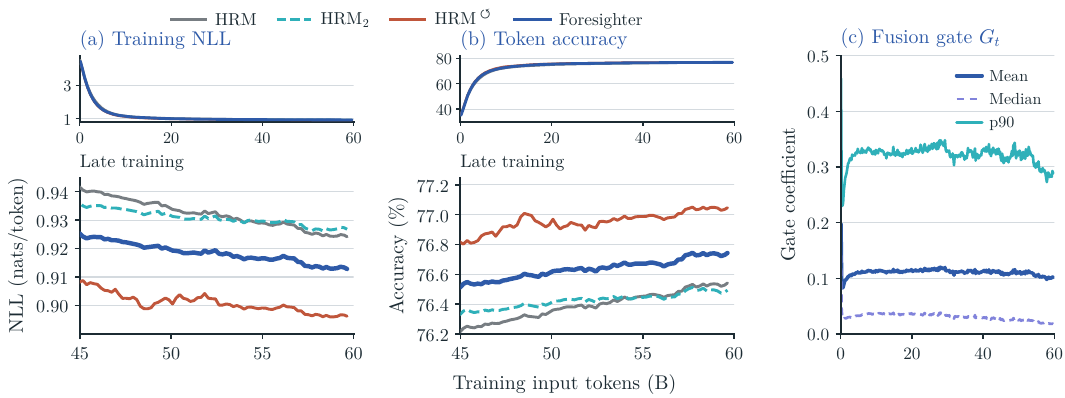}
\caption{\textbf{Dense pretraining dynamics at 1.2B.}
\textbf{(a, b)} Next-token NLL and accuracy on the responses in HRM-Text training batches.
The lower panels show the 45--60B token interval in greater detail.
\textbf{(c)} Mean, median and 90th percentile of the fusion gate $G_t$ across nonpadding tokens and hidden channels.
Curves use 1,000-update means, with EMA decay 0.9 for NLL and accuracy (\Cref{app:dense-diagnostics}).}
\label{fig:dense-training}
\end{figure}

\paragraph{Training dynamics.}
\Cref{fig:dense-training} tracks next-token negative log-likelihood (NLL) and token accuracy on the supervised responses in HRM-Text training batches.
Both metrics improve rapidly at first and more gradually thereafter.
The lower panels highlight the smaller differences between models late in training.

The training metrics and downstream scores rank the models differently.
By the end of training, \hrmshared{} has the lowest NLL and highest token accuracy, yet \method{} achieves a higher 22-task mean.
Similarly, \hrmtwo{} scores higher downstream than HRM despite finishing with slightly higher NLL and lower token accuracy (\Cref{tab:hrm-main} and \Cref{fig:teaser}c).
Sharing KV across cycles may make the training objective easier to optimize for \hrmshared{}.
Prior work also reports better downstream performance at comparable or higher validation loss \citep{liu2023same,saunshi2025reasoning}.
For \method{}, the auxiliary loss rewards accurate forecasts of $x_{t+2}$, so next-token NLL alone may miss some of the benefits of training on this additional target \citep{kaplan2026measuring}.

The fusion gate shows how the refiner incorporates the forecast as training progresses (\Cref{fig:dense-training}c).
Its mean coefficient settles near 0.1 early on, even as NLL and token accuracy continue to improve.
After 55B tokens, the median and 90th percentile average 0.019 and 0.291, respectively.
This gap suggests that the refiner uses the forecast selectively across positions and hidden channels.

\subsection{Extension to MoE pretraining}
\label{sec:moe-results}

We next test whether the gains from dense pretraining carry over to a sparsely activated MoE backbone.
At the same KV budget, \method{} lowers 22-task perplexity by about 6\% relative to MoE and also improves on \moeshared{} (\Cref{tab:marin-downstream}).

\noindent
\begin{minipage}[t]{.50\linewidth}
\vspace{0pt}
\captionsetup{type=table,width=\linewidth,justification=raggedright}
\caption{\textbf{MoE pretraining at a fixed KV budget.}
Reference-continuation perplexity (PPL) after $47.9$B tokens, with eight persistent KV banks per model.
We average task NLLs before exponentiating.}
\label{tab:marin-downstream}
\centering
\small
\setlength{\tabcolsep}{0pt}
\begin{tabular*}{\linewidth}{@{\extracolsep{\fill}}lrrr@{}}
\toprule
Metric & \tablehead{MoE} & \tablehead{\moeshared{}} & \tablehead{\method{}} \\
\midrule
\tablegroup{22-task PPL}$\downarrow$ & 8.70 & 8.28 & \textbf{8.18} \\
Knowledge & 14.05 & 13.36 & \textbf{13.25} \\
Context & 4.07 & 3.68 & \textbf{3.44} \\
General reasoning & 16.55 & 16.61 & \textbf{16.29} \\
Quantitative reasoning & 5.77 & \textbf{5.48} & 5.58 \\
\bottomrule
\end{tabular*}

\end{minipage}\hfill
\begin{minipage}[t]{.47\linewidth}
\vspace{0pt}
\captionsetup{type=figure,width=\linewidth,justification=raggedright}
\includegraphics[width=\linewidth]{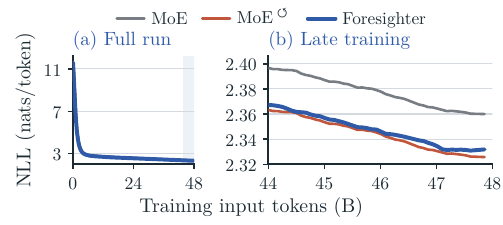}
\caption{\textbf{MoE training NLL.}
Next-token loss over \textbf{(a)} the full run and \textbf{(b)} the 44--48B token interval.
We smooth 20-update means with EMA decay 0.9.}
\label{fig:moe-training}

\end{minipage}\par

\method{} lowers perplexity in all four domains relative to MoE and in three relative to \moeshared{}.
The advantage in contextual understanding carries over from dense pretraining.
In this domain, \method{} achieves its largest relative reduction in perplexity over \moeshared{} (6.4\%) and improves on both baselines on all four tasks (\Cref{tab:marin-post-full}).

Both two-pass models reach lower next-token NLL than MoE (\Cref{fig:moe-training}).
The ranking again depends on the metric. \moeshared{} finishes with slightly lower training NLL than \method{} but higher downstream perplexity.
Together, the two pretraining studies show that both dense and sparsely activated backbones can learn to use foresight from scratch.

\subsection{Ablation studies}
\label{sec:analysis}

The value of looking ahead depends on what the extra pass sees, what it learns to predict and how the refiner uses its forecast.
We study these choices in turn by varying the foresight input, the auxiliary losses and the placement of the previous-state residual.

\paragraph{Foresight input construction.}
The contextual state $h_t$ already encodes the observed prefix.
To test whether the soft draft helps, we compare the draft-conditioned input with a linear projection of $h_t$ in a 660M Transformer trained for 7B tokens.

Across 20 tasks, draft conditioning lowers mean NLL from 1.5466 to 1.5288 and raises mean accuracy by 3.74 percentage points with slightly fewer parameters (\Cref{app:input-construction}).
Both variants learn to predict $x_{t+2}$. The draft-conditioned model also uses the mixture of candidate embeddings to gate features of $h_t$ before the extra pass.

\paragraph{Auxiliary supervision.}
\label{sec:supervision-ablation}
The final NTP loss trains both backbone passes through the refiner.
We test whether the foresight state and the draft also benefit from their own prediction targets.
For a 246M variant of our dense model, we vary the two auxiliary weights in
\[
\mathcal L=\mathcal L_{\mathrm{NTP}}+\lambda_{\mathrm{draft}}\mathcal L_{\mathrm{draft}}+\lambda_{\mathrm{foresight}}\mathcal L_{\mathrm{foresight}}.
\]
Here $\mathcal L_{\mathrm{draft}}$ averages $-\log p_t^{\mathrm{draft}}(x_{t+1})$ over valid targets using the shared output head.
Each included auxiliary loss has weight $0.2$.

\sidefloat[R]{figure}{.57\linewidth}{\centering
\includegraphics[width=\linewidth]{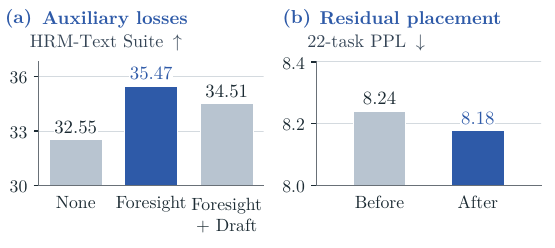}
\captionsetup{width=\linewidth,justification=raggedright}
\captionof{figure}{\textbf{Supervision and residual placement.}
\textbf{(a)} HRM-Text Suite scores under three auxiliary-loss settings for a 246M dense model trained for one epoch.
All variants use the NTP loss. Each active auxiliary loss has weight $0.2$.
\textbf{(b)} MoE perplexity on 22 tasks after $47.9$B training tokens.
The residual uses $u_{t-1}$ to update $h_t$ before fusion (\emph{Before}) or $r_t$ after refinement (\emph{After}).}
\label{fig:ablations}
}
The highest HRM-Text Suite score comes from adding only the foresight loss to NTP (\Cref{fig:ablations}a).
Most of the gain comes from BoolQ, with additional improvements on GSM8K and MATH.
\citet{shomali2026loopmtp} also find that future-token supervision improves math performance in LoopMTP.

Adding draft supervision lowers the mean.
The two auxiliary targets serve different purposes.
We train $u_t$ to anticipate $x_{t+2}$, whereas the draft guides the computation that produces $u_t$.
A draft that predicts $x_{t+1}$ more accurately need not provide a better input for predicting $x_{t+2}$.

\paragraph{Residual placement.}
The previous forecast $u_{t-1}$ already anticipates $x_{t+1}$.
We can use it to guide refinement from the outset or let the refiner form an initial prediction and then revise it using $u_{t-1}$.
We compare these two options in MoE pretraining (\Cref{fig:ablations}b).

Reusing $u_{t-1}$ after refinement gives slightly lower 22-task perplexity than reusing it before fusion (8.18 vs.\ 8.24).
The largest difference is in general reasoning, while contextual understanding and quantitative reasoning favor earlier reuse (\Cref{app:reuse-placement}).
We adopt the later placement, which brings together two estimates of $x_{t+1}$.
The earlier forecast $u_{t-1}$ relies on a draft of $x_t$, whereas the refined state $r_t$ incorporates the observed $x_t$ and the current forecast $u_t$.
We next examine what the earlier forecast contributes once the model has seen $x_t$.
\finishsidefloat

\FloatBarrier

\section{Interpreting \method{}}
\label{sec:foresight-analysis}

We trace how the draft shapes the forecast and how the refiner uses it to choose the next token.
We use teacher forcing on held-out data after Qwen SFT and MoE pretraining (\Cref{app:readouts}).

\subsection{What does the draft pass learn?}
\label{sec:readouts}

\begin{prosepanel}{.515\linewidth}
We train both models without a draft loss.
After SFT, Qwen's draft retains 95.9\% of the pretrained model's correct next-token predictions (\Cref{app:readouts}).
In MoE, the target appears in over 40\% of drafts but almost never ranks first (\Cref{tab:prediction-stages}).
How can the draft guide the foresight pass when the same token ranks first 93.5\% of the time?
\end{prosepanel}\hfill
\begin{minipage}[t]{.46\linewidth}
\vspace{0pt}
\centering
\captionsetup{type=table}
\caption{\textbf{Draft predictions (\%).}
Coverage is the fraction of positions where $x_{t+1}$ is among the top 128 candidates.}
\label{tab:prediction-stages}
\small
\begin{tabular*}{\linewidth}{@{\extracolsep{\fill}}lrr@{}}
\toprule
\tablehead{Metric} & \tablehead{Qwen SFT} & \tablehead{MoE} \\
\midrule
Top-1 accuracy & 71.56 & 0.015 \\
Top-128 coverage & 93.38 & 42.36 \\
Top candidate weight & 59.12 & 60.45 \\

\bottomrule
\end{tabular*}

\end{minipage}

\begin{figure}[!htb]
\centering
\begin{tikzpicture}[x=1pt,y=1pt,text=pageink,font=\fontsize{8.5}{9.5}\selectfont,
    every node/.style={inner sep=1.2pt},
    heading/.style={text=pageaccent,font=\fontsize{10}{11}\selectfont},
    gridline/.style={draw=pageink!17,line width=.45pt},
    axis/.style={draw=pageink,line width=.6pt}]
  \definecolor{moeplot}{HTML}{C0563B}
  \path[use as bounding box] (0,0) rectangle (468,141);
  \node[heading] at (82,133) {(a) How many candidates matter?};
  \node[heading] at (249,133) {(b) Token identities in Qwen};
  \node[heading] at (401,133) {(c) Top-token weight in MoE};

  \foreach \tick in {0,25,50,75,100}{
    \draw[gridline] (26,28+.88*\tick) -- (162,28+.88*\tick);
    \node[left] at (24,28+.88*\tick) {\tick\%};}
  \draw[axis] (26,117) |- (162,28);
  \foreach \i/\lab in {0/1,1/2,2/4,3/8,4/16,5/32,6/64,7/128}
    \node[below] at (27+19.2*\i,26) {\lab};
  \node at (94,5) {Candidates retained ($K$)};
  \node[text=pageaccent] at (90,100) {Qwen SFT};
  \node[text=moeplot] at (124,82) {MoE};
  \newcommand{\draftcurve}[2]{%
    \begin{scope}[shift={(27,28)},x=19.2pt,y=.88pt]
      \ifnum#1=0
        \draw[pageaccent,line width=1.45pt] plot[mark=*,mark size=1.9pt] coordinates {#2};
      \else
        \draw[moeplot,line width=1.3pt] plot[mark=square*,mark size=1.65pt] coordinates {#2};
      \fi
    \end{scope}}

  \foreach \start/\step in {183/5,335/.5}{
    \begin{scope}[shift={(\start,0)}]
      \foreach \i in {0,1,2,3}{
        \draw[gridline] (44*\i,28) -- ++(0,29) (44*\i,78) -- ++(0,21);
        \draw[axis] (44*\i,28) -- ++(0,-2);
        \node[below] at (44*\i,25) {\pgfmathparse{\step*\i}\pgfmathprintnumber{\pgfmathresult}};}
      \draw[axis] (0,28) -- (132,28);
    \end{scope}}
  \node at (325,5) {Increase in forecast NLL ($10^{-3}$ nats per token)};
  \newcommand{\draftbar}[6]{%
    \ifnum#1=0
      \def\unit{8.8}\def\ink{pageaccent}
    \else
      \def\unit{88}\def\ink{moeplot}
    \fi
    \begin{scope}[shift={(183+152*#1,89-42*#2)}]
      \node[anchor=west,inner sep=0pt] at (0,20) {Swap #3};
      \node[anchor=east,inner sep=0pt,text=\ink,font=\bfseries\fontsize{8.5}{9.5}\selectfont]
        at (132,20) {\pgfmathprintnumber[fixed,fixed zerofill,precision=2]{#4}};
      \fill[\ink!85] (0,-6.3) rectangle (\unit*#4,6.3);
      \draw[pageink,line width=.85pt] (\unit*#5,0) -- (\unit*#6,0);
      \foreach \x in {#5,#6}
        \draw[pageink,line width=.85pt] (\unit*\x,-2.4) -- ++(0,4.8);
    \end{scope}}
  \input{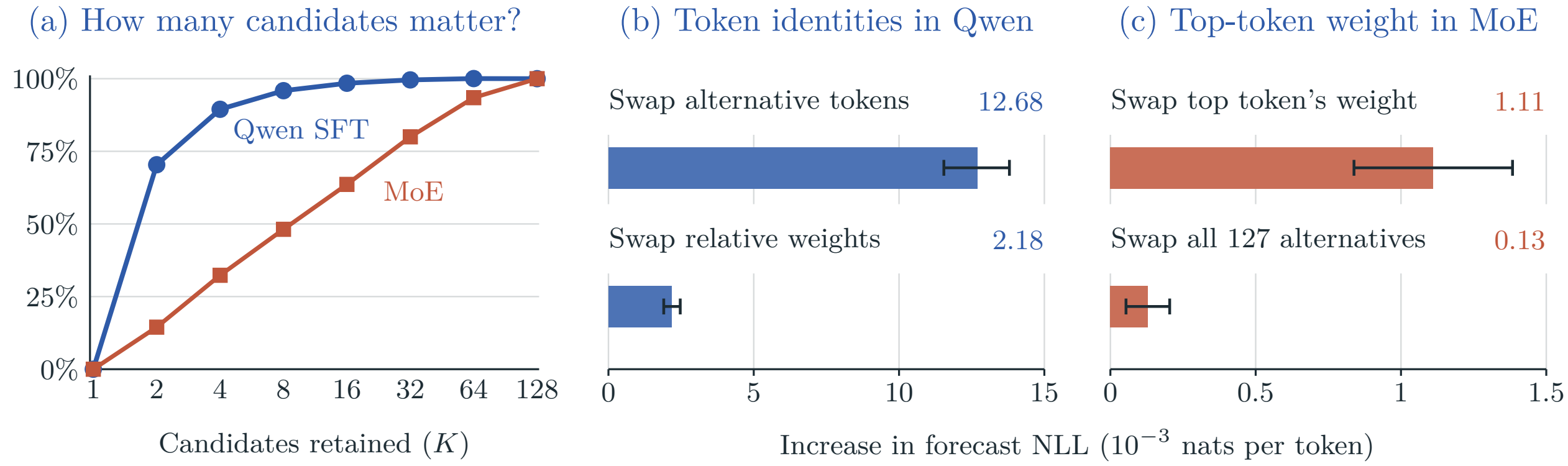}
\end{tikzpicture}
\captionsetup{width=\linewidth,skip=4pt}
\caption{\textbf{How the draft affects the forecast of $x_{t+2}$.}
\textbf{(a)} Fraction of the NLL reduction from $K=1$ to $128$ recovered at each $K$ ($0.0755$ nats in Qwen and $0.0038$ in MoE).
\textbf{(b,c)} We swap one component between drafts with the same top token.
Bars show the increase in forecast NLL on separate scales, with paired 95\% intervals.
\Cref{tab:draft-swaps} gives all four swaps for both models.}
\label{fig:draft-use}
\end{figure}

The input gate in Eq.~\eqref{eq:foresight-input} sees the entire mixture.
In both models the top token receives about 60\% of the weight on average, leaving the rest for 127 alternatives.
To see how many candidates matter, we vary $K$ at inference.
With four candidates, Qwen recovers 89\% of the drop in forecast NLL from $K=1$ to $128$, compared with 32\% of a much smaller drop in MoE (\Cref{fig:draft-use}a).

Increasing $K$ adds alternatives and reduces the weight on the top token.
To separate these effects, we swap draft components between contexts with the same top token.

In Qwen, swapping the alternative tokens at fixed weights raises forecast NLL nearly six times as much as swapping their weights alone (\Cref{fig:draft-use}b).
These tokens also help predict $x_{t+1}$. Removing them without reweighting the top token raises next-token NLL by $0.0023$ nats (\Cref{tab:draft-losses}).
In MoE, swapping the top token's weight raises forecast NLL more than swapping all 127 alternatives and their relative weights together (\Cref{fig:draft-use}c).
The draft thus guides the forecast in different ways.
Qwen draws on the identities of alternative tokens, while in MoE the top token's weight carries information about the prefix even when the token itself stays the same.

\subsection{Which errors does the residual update correct?}
\label{sec:corrections}

The refiner has two estimates of $x_{t+1}$. The earlier forecast $u_{t-1}$ relies on a draft of $x_t$, while $r_t$ uses the observed token and is more accurate (\Cref{tab:forecast-readouts}).
In Qwen, the residual update corrects 29,507 errors at $r_t$ and introduces 22,720 new ones, a net gain of 6,787 correct predictions (\Cref{app:readouts}).

\begin{figure}[!htb]
\centering
\begin{tikzpicture}[x=1pt,y=1pt,text=pageink,font=\fontsize{8.4}{9.2}\selectfont,
    every node/.style={inner sep=1.3pt},heading/.style={text=pageaccent,font=\fontsize{10}{11}\selectfont},
    gridline/.style={draw=pageink!17,line width=.45pt},
    axis/.style={draw=pageink,line width=.6pt}]
  \definecolor{early}{HTML}{C0563B}
  \path[use as bounding box] (0,0) rectangle (468,152);
  \node[heading] at (77,144) {(a) Correction rate};
  \node[heading] at (262,144) {(b) Qwen SFT};
  \node[heading] at (400,144) {(c) MoE pretraining};
  \newcommand{\pointmark}[4]{\filldraw[draw=#3,fill=#4,line width=1pt] (#1,#2) circle (2.3pt);}
  \pointmark{16}{125}{pageaccent}{pageaccent}
  \node[right] at (20,125) {$u_{t-1}$ correct};
  \pointmark{82}{125}{pagemuted}{white}
  \node[right] at (86,125) {$u_{t-1}$ incorrect};
  \newcommand{\barlegend}[3]{%
    \fill[#2] (#1,122.5) rectangle ++(8,5);
    \node[right] at (#1+10,125) {#3};}
  \barlegend{215}{early}{3B tokens}
  \barlegend{272}{pageaccent}{6B tokens}
  \barlegend{369}{pageaccent}{47.9B tokens}
  \foreach \tick in {0,20,40,60}{
    \draw[gridline] (24,26+1.26*\tick) -- (153,26+1.26*\tick);
    \node[left] at (22,26+1.26*\tick) {\tick\%};}
  \draw[axis] (24,111) |- (153,26);
  \newcommand{\corrections}[4]{%
    \pgfmathsetmacro{\cx}{36+50*#1}
    \draw[pageink!32,line width=1.6pt] (\cx,26+1.26*#4) -- (\cx,26+1.26*#3);
    \pointmark{\cx}{26+1.26*#3}{pageaccent}{pageaccent}
    \pointmark{\cx}{26+1.26*#4}{pagemuted}{white}
    \node[above,text=pageaccent] at (\cx,29+1.26*#3) {#3};
    \node[right,text=pagemuted] at (\cx+2,30+1.26*#4) {#4};
    \node[align=center] at (\cx,13) {#2};}
  \def\previous{100}\def\current{79}\def\both{58}\def\excess{36}
  \fill[laBlue!65] (158,26) rectangle (467,46.5);
  \foreach \label/\cy in {$u_{t-1}$/\previous,$u_t$/\current,Both/\both,Interaction/\excess}
    \node[left] at (206,\cy) {\label};
  \foreach \start in {216,348}{
    \foreach \tick in {0,...,4}
      \draw[gridline] (\start+23*\tick,26) -- ++(0,85);
    \draw[axis] (\start,111) |- (\start+92,26);
    \node at (\start+46,4) {Accuracy drop (pp)};}
  \foreach \tick/\lab in {0/0,1/0.05,2/0.10,3/0.15,4/0.20}{
    \node[below] at (216+23*\tick,24) {\lab};
    \node[below] at (348+23*\tick,24) {\inteval{5*\tick}};}
  \newcommand{\exchange}[5]{%
    \ifnum#1=2
      \def\base{348}\def\unit{4.6}\def\dy{0}\def\halfbar{4.6}\def\digits{2}%
    \else
      \def\base{216}\def\unit{460}\def\dy{\ifnum#1=0 4.6\else -4.6\fi}\def\halfbar{2.95}\def\digits{3}%
    \fi
    \ifnum#1=0 \def\ink{early}\else \def\ink{pageaccent}\fi
    \begin{scope}[shift={(\base,\csname #2\endcsname+\dy)}]
      \fill[\ink!83] (0,-\halfbar) rectangle (\unit*#3,\halfbar);
      \draw[pageink,line width=.7pt] (\unit*#4,0) -- (\unit*#5,0);
      \foreach \endpoint in {#4,#5}
        \draw[pageink,line width=.7pt] (\unit*\endpoint,-1.65) -- ++(0,3.3);
      \node[left,inner sep=0pt,font=\fontsize{8.1}{8.6}\selectfont] at (116,0)
        {\pgfmathprintnumber[fixed,fixed zerofill,precision=\digits]{#3}};
    \end{scope}}
  \input{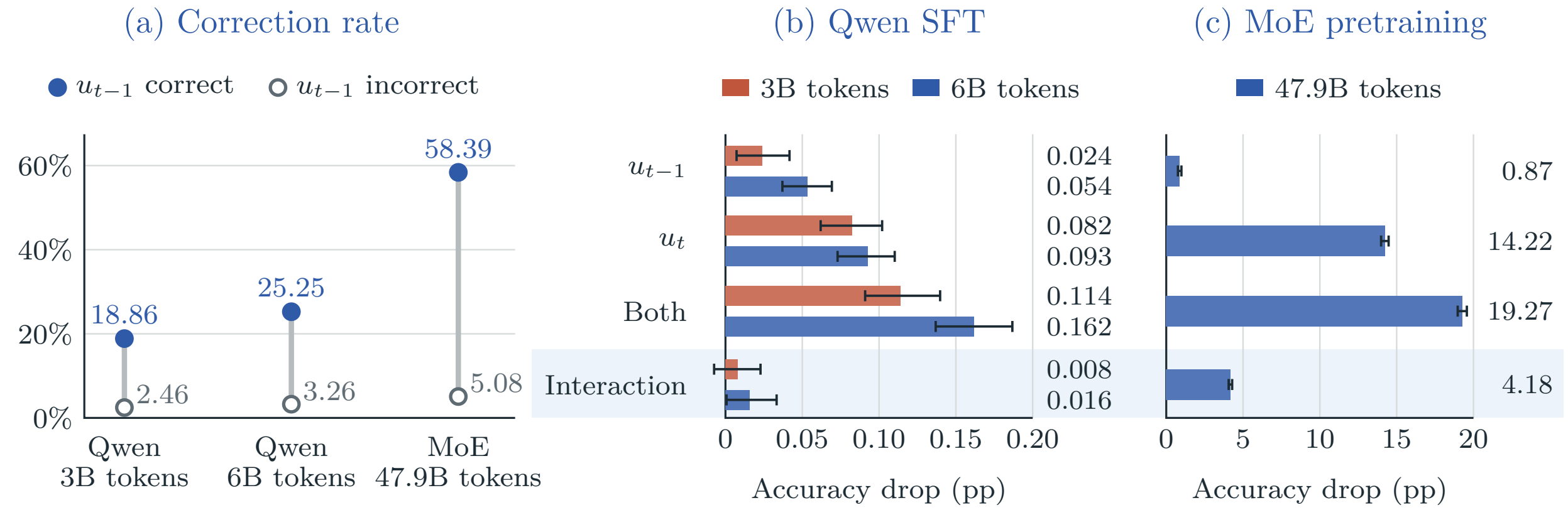}
\end{tikzpicture}
\captionsetup{width=\linewidth,skip=4pt}
\caption{\textbf{Error correction and the role of each forecast.}
\textbf{(a)} Fraction of errors at $r_t$ corrected by the residual update, grouped by whether $u_{t-1}$ ranked the target first.
\textbf{(b,c)} Accuracy drop (pp) after swapping $u_{t-1}$, the current forecast $u_t$, or both between matched contexts.
\emph{Interaction} is the joint drop minus the sum of the individual drops.
Whiskers show paired 95\% bootstrap intervals.
Qwen and MoE use different horizontal scales. Both Qwen checkpoints are from one SFT run.}
\label{fig:forecast-effects}
\end{figure}

When $r_t$ is wrong, the refiner could simply fall back on the earlier prediction.
In Qwen, the update corrects 25\% of errors when $u_{t-1}$ was right and 3\% when both states were wrong (\Cref{fig:forecast-effects}a).
The latter case is about 17 times as common.
Shared errors thus account for 69\% of corrections in Qwen and 46\% in MoE.
In these cases, the refiner recovers a token that neither state ranks first on its own.

\subsection{Does the refiner rely on both forecasts?}
\label{sec:swaps}

When we set $u_{t-1}$ to zero, the residual update still has access to $E(x_t)$ and to $r_t$, which already incorporates the current forecast $u_t$.
With these inputs alone, the update improves accuracy in both models (\Cref{tab:state-swaps}).
To test whether the earlier forecast adds information specific to the prefix, we swap only $u_{t-1}$ between contexts ending in the same token.
On matched Qwen positions where both states were wrong, corrections fall from 9,237 to 8,416 (\Cref{app:swaps}).
Even when its first choice is wrong, the earlier forecast carries useful information about the prefix.

Swapping $u_{t-1}$ lowers Qwen's accuracy by 0.024 percentage points halfway through SFT and 0.054 points at the end (\Cref{fig:forecast-effects}b).
In both models, swapping $u_t$ hurts accuracy on $x_{t+1}$ even more.
Although trained to predict $x_{t+2}$, this forecast already helps the model choose $x_{t+1}$.

If one forecast can compensate for the other, swapping $u_{t-1}$ should have a larger effect when we also swap $u_t$.
In Qwen, the two accuracy drops are nearly additive.
In MoE, swapping $u_{t-1}$ lowers accuracy by 0.87 percentage points when $u_t$ is intact and by 5.05 points when $u_t$ has already been swapped (\Cref{fig:forecast-effects}c).
In both models, the current forecast has a larger effect on next-token accuracy.
In MoE, the earlier forecast may partly compensate when the current one no longer fits the prefix.

\FloatBarrier

\section{Conclusion}
\label{sec:conclusion}

\method{} scales test-time compute by predicting what follows a draft without storing a second backbone KV history.
The same forecast helps the model choose the next token and remains useful once that token is known.
\method{} raises the 22-task mean over standard Qwen SFT.
Its advantage over shared-KV looping extends from Qwen SFT to dense and MoE pretraining.

\paragraph{Limitations.}
Each main comparison uses one seed.
Our dense backbone is narrower than HRM's, and only HRM uses truncated backpropagation.
Our resource analysis focuses on estimated forward FLOPs and persistent KV storage.

\paragraph{Use of AI.}
We used OpenAI Codex to write code, run experiments, and draft the manuscript.

\clearpage
\bibliographystyle{bibliography/ims}
\bibliography{bibliography/refs}

\begin{thebibliography}{57}
\expandafter\ifx\csname natexlab\endcsname\relax\def\natexlab#1{#1}\fi
\expandafter\ifx\csname url\endcsname\relax
  \def\url#1{\texttt{#1}}\fi
\expandafter\ifx\csname urlprefix\endcsname\relax\def\urlprefix{}\fi

\bibitem[{Ainslie et~al.(2023)Ainslie, Lee-Thorp, de~Jong, Zemlyanskiy,
  Lebr{\'o}n and Sanghai}]{ainslie2023gqa}
\text{Ainslie, J.}, \text{Lee-Thorp, J.}, \text{de~Jong, M.},
  \text{Zemlyanskiy, Y.}, \text{Lebr{\'o}n, F.} and \text{Sanghai, S.} (2023).
\newblock {GQA: Training Generalized Multi-Query Transformer Models from
  Multi-Head Checkpoints}.
\newblock In \textit{Proceedings of the 2023 Conference on Empirical Methods in
  Natural Language Processing}.
\newline\urlprefix\url{https://aclanthology.org/2023.emnlp-main.298/}

\bibitem[{Alayrac et~al.(2022)Alayrac, Donahue, Luc, Miech, Barr, Hasson, Lenc,
  Mensch, Millican, Reynolds, Ring, Rutherford, Cabi, Han, Gong, Samangooei,
  Monteiro, Menick, Borgeaud, Brock, Nematzadeh, Sharifzadeh, Binkowski,
  Barreira, Vinyals, Zisserman and Simonyan}]{alayrac2022flamingo}
\text{Alayrac, J.-B.}, \text{Donahue, J.}, \text{Luc, P.}, \text{Miech, A.},
  \text{Barr, I.}, \text{Hasson, Y.}, \text{Lenc, K.}, \text{Mensch, A.},
  \text{Millican, K.}, \text{Reynolds, M.}, \text{Ring, R.}, \text{Rutherford,
  E.}, \text{Cabi, S.}, \text{Han, T.}, \text{Gong, Z.}, \text{Samangooei, S.},
  \text{Monteiro, M.}, \text{Menick, J.}, \text{Borgeaud, S.}, \text{Brock,
  A.}, \text{Nematzadeh, A.}, \text{Sharifzadeh, S.}, \text{Binkowski, M.},
  \text{Barreira, R.}, \text{Vinyals, O.}, \text{Zisserman, A.} and
  \text{Simonyan, K.} (2022).
\newblock {Flamingo: a Visual Language Model for Few-Shot Learning}.
\newblock In \textit{Advances in Neural Information Processing Systems}.
\newline\urlprefix\url{https://arxiv.org/abs/2204.14198}

\bibitem[{Bae et~al.(2025)Bae, Fisch, Harutyunyan, Ji, Kim and
  Schuster}]{bae2025relaxed}
\text{Bae, S.}, \text{Fisch, A.}, \text{Harutyunyan, H.}, \text{Ji, Z.},
  \text{Kim, S.} and \text{Schuster, T.} (2025).
\newblock {Relaxed Recursive Transformers: Effective Parameter Sharing with
  Layer-wise LoRA}.
\newblock In \textit{International Conference on Learning Representations
  (ICLR)}.

\bibitem[{Chen et~al.(2025)Chen, Hui, Cui, Yang, Liu, Sun, Lin and
  Liu}]{chen2025parscale}
\text{Chen, M.}, \text{Hui, B.}, \text{Cui, Z.}, \text{Yang, J.}, \text{Liu,
  D.}, \text{Sun, J.}, \text{Lin, J.} and \text{Liu, Z.} (2025).
\newblock {Parallel Scaling Law for Language Models}.
\newblock \textit{arXiv preprint arXiv:2505.10475}.
\newline\urlprefix\url{https://arxiv.org/abs/2505.10475v1}

\bibitem[{Cho et~al.(2014)Cho, van Merri{\"e}nboer, Gulcehre, Bahdanau,
  Bougares, Schwenk and Bengio}]{cho2014gru}
\text{Cho, K.}, \text{van Merri{\"e}nboer, B.}, \text{Gulcehre, C.},
  \text{Bahdanau, D.}, \text{Bougares, F.}, \text{Schwenk, H.} and
  \text{Bengio, Y.} (2014).
\newblock {Learning Phrase Representations using RNN Encoder--Decoder for
  Statistical Machine Translation}.
\newblock In \textit{Proceedings of the 2014 Conference on Empirical Methods in
  Natural Language Processing (EMNLP)}.
\newline\urlprefix\url{https://aclanthology.org/D14-1179/}

\bibitem[{Conchello~Vendrell et~al.(2026)Conchello~Vendrell, Padres~Masdemont,
  Grillo, Ros-Giralt, Behboodi and Massoli}]{conchello2026melt}
\text{Conchello~Vendrell, V.}, \text{Padres~Masdemont, A.}, \text{Grillo, N.},
  \text{Ros-Giralt, J.}, \text{Behboodi, A.} and \text{Massoli, F.~V.} (2026).
\newblock {Memory-Efficient Looped Transformer: Decoupling Compute from Memory
  in Looped Language Models}.
\newblock \textit{arXiv preprint arXiv:2605.07721}.
\newline\urlprefix\url{https://arxiv.org/abs/2605.07721v3}

\bibitem[{{DeepSeek-AI}(2024{\natexlab{a}})}]{deepseekai2024deepseekv2}
\text{{DeepSeek-AI}} (2024{\natexlab{a}}).
\newblock {DeepSeek-V2: A Strong, Economical, and Efficient Mixture-of-Experts
  Language Model}.
\newblock \textit{arXiv preprint arXiv:2405.04434}.
\newline\urlprefix\url{https://arxiv.org/abs/2405.04434v5}

\bibitem[{{DeepSeek-AI}(2024{\natexlab{b}})}]{deepseekai2024deepseekv3}
\text{{DeepSeek-AI}} (2024{\natexlab{b}}).
\newblock {DeepSeek-V3 Technical Report}.
\newblock \textit{arXiv preprint arXiv:2412.19437}.

\bibitem[{Dehghani et~al.(2019)Dehghani, Gouws, Vinyals, Uszkoreit and
  Kaiser}]{dehghani2019universal}
\text{Dehghani, M.}, \text{Gouws, S.}, \text{Vinyals, O.}, \text{Uszkoreit, J.}
  and \text{Kaiser, {\L}.} (2019).
\newblock {Universal Transformers}.
\newblock In \textit{International Conference on Learning Representations
  (ICLR)}.

\bibitem[{Fellbaum(1998)}]{fellbaum1998wordnet}
\text{Fellbaum, C.} (ed.)  (1998).
\newblock \textit{{WordNet}: An Electronic Lexical Database}.
\newblock MIT Press.

\bibitem[{Fu et~al.(2026)Fu, Guo, Wang, Zhu, Lee, Jiao, Russell and
  Mei}]{fu2026discoloop}
\text{Fu, H.}, \text{Guo, T.}, \text{Wang, Z.}, \text{Zhu, H.}, \text{Lee,
  J.~D.}, \text{Jiao, J.}, \text{Russell, S.} and \text{Mei, S.} (2026).
\newblock {DiscoLoop: Looping Discrete Embeddings and Continuous Hidden States
  for Multi-hop Reasoning}.
\newblock \textit{arXiv preprint arXiv:2607.00341}.
\newline\urlprefix\url{https://arxiv.org/abs/2607.00341v2}

\bibitem[{Geiping et~al.(2025)Geiping, McLeish, Jain, Kirchenbauer, Singh,
  Bartoldson, Kailkhura, Bhatele and Goldstein}]{geiping2025scaling}
\text{Geiping, J.}, \text{McLeish, S.}, \text{Jain, N.}, \text{Kirchenbauer,
  J.}, \text{Singh, S.}, \text{Bartoldson, B.~R.}, \text{Kailkhura, B.},
  \text{Bhatele, A.} and \text{Goldstein, T.} (2025).
\newblock {Scaling up Test-Time Compute with Latent Reasoning: A Recurrent
  Depth Approach}.
\newblock \textit{arXiv preprint arXiv:2502.05171}.

\bibitem[{Gerontopoulos et~al.(2025)Gerontopoulos, Gidaris and
  Komodakis}]{gerontopoulos2025registers}
\text{Gerontopoulos, A.}, \text{Gidaris, S.} and \text{Komodakis, N.} (2025).
\newblock {Multi-Token Prediction Needs Registers}.
\newblock In \textit{Advances in Neural Information Processing Systems}.
\newline\urlprefix\url{https://arxiv.org/abs/2505.10518v1}

\bibitem[{Gloeckle et~al.(2024)Gloeckle, Idrissi, Rozi{\`e}re, Lopez-Paz and
  Synnaeve}]{gloeckle2024better}
\text{Gloeckle, F.}, \text{Idrissi, B.~Y.}, \text{Rozi{\`e}re, B.},
  \text{Lopez-Paz, D.} and \text{Synnaeve, G.} (2024).
\newblock {Better \& Faster Large Language Models via Multi-token Prediction}.
\newblock \textit{arXiv preprint arXiv:2404.19737}.

\bibitem[{Goyal et~al.(2017)Goyal, Dyer and
  Berg-Kirkpatrick}]{goyal2017differentiable}
\text{Goyal, K.}, \text{Dyer, C.} and \text{Berg-Kirkpatrick, T.} (2017).
\newblock {Differentiable Scheduled Sampling for Credit Assignment}.
\newblock In \textit{Proceedings of the 55th Annual Meeting of the Association
  for Computational Linguistics (Volume 2: Short Papers)}.

\bibitem[{Gozeten et~al.(2025)Gozeten, Ildiz, Zhang, Harutyunyan, Rawat and
  Oymak}]{gozeten2025cot2}
\text{Gozeten, H.~A.}, \text{Ildiz, M.~E.}, \text{Zhang, X.},
  \text{Harutyunyan, H.}, \text{Rawat, A.~S.} and \text{Oymak, S.} (2025).
\newblock {Continuous Chain of Thought Enables Parallel Exploration and
  Reasoning}.
\newblock \textit{arXiv preprint arXiv:2505.23648}.
\newline\urlprefix\url{https://arxiv.org/abs/2505.23648v3}

\bibitem[{Hao et~al.(2024)Hao, Sukhbaatar, Su, Li, Hu, Weston and
  Tian}]{hao2024coconut}
\text{Hao, S.}, \text{Sukhbaatar, S.}, \text{Su, D.}, \text{Li, X.}, \text{Hu,
  Z.}, \text{Weston, J.} and \text{Tian, Y.} (2024).
\newblock {Training Large Language Models to Reason in a Continuous Latent
  Space}.
\newblock \textit{arXiv preprint arXiv:2412.06769}.

\bibitem[{Hill et~al.(2015)Hill, Reichart and Korhonen}]{hill2015simlex}
\text{Hill, F.}, \text{Reichart, R.} and \text{Korhonen, A.} (2015).
\newblock {SimLex-999}: Evaluating semantic models with (genuine) similarity
  estimation.
\newblock \textit{Computational Linguistics}, \textbf{41} 665--695.

\bibitem[{Kaplan(2026)}]{kaplan2026measuring}
\text{Kaplan, J.} (2026).
\newblock {Measuring model capabilities for pacing the frontier}.
\newblock Anthropic research blog.
\newline\urlprefix\url{https://www.anthropic.com/research/measuring-capabilities-pacing-frontier}

\bibitem[{Kwon et~al.(2023)Kwon, Li, Zhuang, Sheng, Zheng, Yu, Gonzalez, Zhang
  and Stoica}]{kwon2023efficient}
\text{Kwon, W.}, \text{Li, Z.}, \text{Zhuang, S.}, \text{Sheng, Y.},
  \text{Zheng, L.}, \text{Yu, C.~H.}, \text{Gonzalez, J.~E.}, \text{Zhang, H.}
  and \text{Stoica, I.} (2023).
\newblock {Efficient Memory Management for Large Language Model Serving with
  PagedAttention}.
\newblock In \textit{Proceedings of the 29th Symposium on Operating Systems
  Principles}.

\bibitem[{Liu et~al.(2023)Liu, Xie, Li and Ma}]{liu2023same}
\text{Liu, H.}, \text{Xie, S.~M.}, \text{Li, Z.} and \text{Ma, T.} (2023).
\newblock {Same Pre-training Loss, Better Downstream: Implicit Bias Matters for
  Language Models}.
\newblock In \textit{Proceedings of the 40th International Conference on
  Machine Learning (ICML)}.
\newline\urlprefix\url{https://proceedings.mlr.press/v202/liu23ao.html}

\bibitem[{Liu et~al.(2024)Liu, Pfeiffer, Wu, Xie and
  Szlam}]{liu2024deliberation}
\text{Liu, L.}, \text{Pfeiffer, J.}, \text{Wu, J.}, \text{Xie, J.} and
  \text{Szlam, A.} (2024).
\newblock {Deliberation in Latent Space via Differentiable Cache Augmentation}.
\newblock \textit{arXiv preprint arXiv:2412.17747}.
\newline\urlprefix\url{https://arxiv.org/abs/2412.17747}

\bibitem[{McLeish et~al.(2025)McLeish, Li, Kirchenbauer, Kalra, Bartoldson,
  Kailkhura, Schwarzschild, Geiping, Goldstein and
  Goldblum}]{mcleish2025teaching}
\text{McLeish, S.}, \text{Li, A.}, \text{Kirchenbauer, J.}, \text{Kalra,
  D.~S.}, \text{Bartoldson, B.~R.}, \text{Kailkhura, B.}, \text{Schwarzschild,
  A.}, \text{Geiping, J.}, \text{Goldstein, T.} and \text{Goldblum, M.} (2025).
\newblock {Teaching Pretrained Language Models to Think Deeper with Retrofitted
  Recurrence}.
\newblock \textit{arXiv preprint arXiv:2511.07384}.

\bibitem[{Mehra et~al.(2026)Mehra, Hern{\'a}ndez-Cano and
  Jaggi}]{mehra2026lalor}
\text{Mehra, S.}, \text{Hern{\'a}ndez-Cano, A.} and \text{Jaggi, M.} (2026).
\newblock {Can the Future Inform the Present? Investigating Latent Lookahead
  Refinement via Multi-Token Prediction}.
\newblock In \textit{Latent \& Implicit Thinking Workshop at the International
  Conference on Learning Representations (ICLR)}.
\newline\urlprefix\url{https://openreview.net/forum?id=W4Eh0MHqa4}

\bibitem[{Mehta and Neyshabur(2022)}]{bigbench_cs_algorithms}
\text{Mehta, H.} and \text{Neyshabur, B.} (2022).
\newblock {CS Algorithms}.
\newblock BIG-bench task,
  \url{https://github.com/google/BIG-bench/tree/main/bigbench/benchmark_tasks/cs_algorithms}.

\bibitem[{Mihaylova and Martins(2019)}]{mihaylova2019scheduled}
\text{Mihaylova, T.} and \text{Martins, A. F.~T.} (2019).
\newblock {Scheduled Sampling for Transformers}.
\newblock In \textit{Proceedings of the 57th Annual Meeting of the Association
  for Computational Linguistics: Student Research Workshop}.

\bibitem[{Monea et~al.(2026)Monea, Ramji, El-Kurdi, Lastras, Artzi, Godey and
  Fernandez~Astudillo}]{monea2026sharedmemory}
\text{Monea, G.}, \text{Ramji, K.}, \text{El-Kurdi, Y.}, \text{Lastras, L.~A.},
  \text{Artzi, Y.}, \text{Godey, N.} and \text{Fernandez~Astudillo, R.} (2026).
\newblock {The Surprising Effectiveness of Shared Memory in Looped
  Transformers}.
\newblock \textit{arXiv preprint arXiv:2610.02383}.

\bibitem[{Noci et~al.(2026)Noci, Bachmann, Moosavi-Dezfooli and
  Nabi}]{noci2026lookahead}
\text{Noci, L.}, \text{Bachmann, G.}, \text{Moosavi-Dezfooli, S.-M.} and
  \text{Nabi, M.} (2026).
\newblock {Thinking into the Future: Latent Lookahead Training for
  Transformers}.
\newblock \textit{arXiv preprint arXiv:2603.20219}.

\bibitem[{O'Neill and Reid(2026)}]{oneill2026looped}
\text{O'Neill, J.} and \text{Reid, F.} (2026).
\newblock {Looped Latent Attention: Cross-Loop KV Compression for Looped
  Transformers}.
\newblock \textit{arXiv preprint arXiv:2607.15456}.
\newline\urlprefix\url{https://arxiv.org/abs/2607.15456v2}

\bibitem[{Penedo et~al.(2024)Penedo, Kydl{\'i}{\v c}ek, Ben~Allal, Lozhkov,
  Mitchell, Raffel, von Werra and Wolf}]{penedo2024fineweb}
\text{Penedo, G.}, \text{Kydl{\'i}{\v c}ek, H.}, \text{Ben~Allal, L.},
  \text{Lozhkov, A.}, \text{Mitchell, M.}, \text{Raffel, C.}, \text{von Werra,
  L.} and \text{Wolf, T.} (2024).
\newblock The {FineWeb} datasets: Decanting the web for the finest text data at
  scale.

\bibitem[{Pham et~al.(2024)Pham, Liu, Yang, Chen, Liu, Yuan, Plummer, Wang and
  Yang}]{pham2024cipher}
\text{Pham, C.}, \text{Liu, B.}, \text{Yang, Y.}, \text{Chen, Z.}, \text{Liu,
  T.}, \text{Yuan, J.}, \text{Plummer, B.~A.}, \text{Wang, Z.} and \text{Yang,
  H.} (2024).
\newblock {Let Models Speak Ciphers: Multiagent Debate through Embeddings}.
\newblock In \textit{International Conference on Learning Representations
  (ICLR)}.

\bibitem[{{Qwen Team}(2026)}]{qwenteam2026qwen35}
\text{{Qwen Team}} (2026).
\newblock {Qwen3.5: Towards Native Multimodal Agents}.
\newline\urlprefix\url{https://qwen.ai/blog?id=qwen3.5}

\bibitem[{Saunshi et~al.(2025)Saunshi, Dikkala, Li, Kumar and
  Reddi}]{saunshi2025reasoning}
\text{Saunshi, N.}, \text{Dikkala, N.}, \text{Li, Z.}, \text{Kumar, S.} and
  \text{Reddi, S.~J.} (2025).
\newblock {Reasoning with Latent Thoughts: On the Power of Looped
  Transformers}.
\newblock In \textit{International Conference on Learning Representations
  (ICLR)}.

\bibitem[{Schwethelm et~al.(2026)Schwethelm, Rueckert and
  Kaissis}]{schwethelm2026how}
\text{Schwethelm, K.}, \text{Rueckert, D.} and \text{Kaissis, G.} (2026).
\newblock {How Much Is One Recurrence Worth? Iso-Depth Scaling Laws for Looped
  Language Models}.
\newblock \textit{arXiv preprint arXiv:2604.21106}.

\bibitem[{Shazeer(2020)}]{shazeer2020glu}
\text{Shazeer, N.} (2020).
\newblock {GLU Variants Improve Transformer}.
\newblock \textit{arXiv preprint arXiv:2002.05202}.
\newline\urlprefix\url{https://arxiv.org/abs/2002.05202}

\bibitem[{Shomali et~al.(2026)Shomali, Frey, Berghaus, Koehler and
  Ali}]{shomali2026loopmtp}
\text{Shomali, B.}, \text{Frey, M.}, \text{Berghaus, D.}, \text{Koehler, J.}
  and \text{Ali, M.} (2026).
\newblock {LoopMTP: A Looped Transformer Guided by Latent Multi-Token
  Prediction}.
\newblock \textit{arXiv preprint arXiv:2608.03624}.
\newline\urlprefix\url{https://arxiv.org/abs/2608.03624}

\bibitem[{Srivastava et~al.(2015)Srivastava, Greff and
  Schmidhuber}]{srivastava2015highway}
\text{Srivastava, R.~K.}, \text{Greff, K.} and \text{Schmidhuber, J.} (2015).
\newblock {Highway Networks}.
\newblock \textit{arXiv preprint arXiv:1505.00387}.
\newline\urlprefix\url{https://arxiv.org/abs/1505.00387}

\bibitem[{Sun et~al.(2026)Sun, Dong, Ye, Huang, Wang and
  Wei}]{sun2026universalyoco}
\text{Sun, Y.}, \text{Dong, L.}, \text{Ye, T.}, \text{Huang, S.}, \text{Wang,
  J.} and \text{Wei, F.} (2026).
\newblock {Universal YOCO for Efficient Depth Scaling}.
\newblock \textit{arXiv preprint arXiv:2604.01220}.

\bibitem[{Sun et~al.(2024)Sun, Dong, Zhu, Huang, Wang, Ma, Zhang, Wang and
  Wei}]{sun2024yoco}
\text{Sun, Y.}, \text{Dong, L.}, \text{Zhu, Y.}, \text{Huang, S.}, \text{Wang,
  W.}, \text{Ma, S.}, \text{Zhang, Q.}, \text{Wang, J.} and \text{Wei, F.}
  (2024).
\newblock {You Only Cache Once: Decoder-Decoder Architectures for Language
  Models}.
\newblock \textit{arXiv preprint arXiv:2405.05254}.
\newline\urlprefix\url{https://arxiv.org/abs/2405.05254v1}

\bibitem[{Suzgun et~al.(2022)Suzgun, Scales, Sch{\"a}rli, Gehrmann, Tay, Chung,
  Chowdhery, Le, Chi, Zhou and Wei}]{suzgun2022bbh}
\text{Suzgun, M.}, \text{Scales, N.}, \text{Sch{\"a}rli, N.}, \text{Gehrmann,
  S.}, \text{Tay, Y.}, \text{Chung, H.~W.}, \text{Chowdhery, A.}, \text{Le,
  Q.~V.}, \text{Chi, E.~H.}, \text{Zhou, D.} and \text{Wei, J.} (2022).
\newblock {Challenging BIG-Bench Tasks and Whether Chain-of-Thought Can Solve
  Them}.
\newblock \textit{arXiv preprint arXiv:2210.09261}.

\bibitem[{{Team Olmo}(2025)}]{teamolmo2025olmo3}
\text{{Team Olmo}} (2025).
\newblock {Olmo 3}.
\newblock \textit{arXiv preprint arXiv:2512.13961}.
\newline\urlprefix\url{https://arxiv.org/abs/2512.13961}

\bibitem[{Vaswani et~al.(2017)Vaswani, Shazeer, Parmar, Uszkoreit, Jones,
  Gomez, Kaiser and Polosukhin}]{vaswani2017attention}
\text{Vaswani, A.}, \text{Shazeer, N.}, \text{Parmar, N.}, \text{Uszkoreit,
  J.}, \text{Jones, L.}, \text{Gomez, A.~N.}, \text{Kaiser, {\L}.} and
  \text{Polosukhin, I.} (2017).
\newblock {Attention Is All You Need}.
\newblock In \textit{Advances in Neural Information Processing Systems},
  vol.~30.

\bibitem[{Wang et~al.(2025)Wang, Li, Sun, Chen, Liu, Wu, Lu, Song and
  Abbasi~Yadkori}]{wang2025hierarchical}
\text{Wang, G.}, \text{Li, J.}, \text{Sun, Y.}, \text{Chen, X.}, \text{Liu,
  C.}, \text{Wu, Y.}, \text{Lu, M.}, \text{Song, S.} and \text{Abbasi~Yadkori,
  Y.} (2025).
\newblock {Hierarchical Reasoning Model}.
\newblock \textit{arXiv preprint arXiv:2506.21734}.

\bibitem[{Wang et~al.(2026{\natexlab{a}})Wang, Liu, Wang, Zhou, Sun, Wu, Zhen,
  Scimeca and Abbasi~Yadkori}]{wang2026hrmtext}
\text{Wang, G.}, \text{Liu, C.}, \text{Wang, C.}, \text{Zhou, C.}, \text{Sun,
  Y.}, \text{Wu, Y.}, \text{Zhen, S.}, \text{Scimeca, L.} and
  \text{Abbasi~Yadkori, Y.} (2026{\natexlab{a}}).
\newblock {HRM-Text: Efficient Pretraining Beyond Scaling}.
\newblock \textit{arXiv preprint arXiv:2605.20613}.
\newline\urlprefix\url{https://arxiv.org/abs/2605.20613}

\bibitem[{Wang et~al.(2026{\natexlab{b}})Wang, Cai, Zhan, Dong, Fan, de~Rosa,
  Pearce and Langford}]{wang2026fullbandwidth}
\text{Wang, X.}, \text{Cai, Z.}, \text{Zhan, Z.}, \text{Dong, H.}, \text{Fan,
  Y.}, \text{de~Rosa, G.}, \text{Pearce, T.} and \text{Langford, J.}
  (2026{\natexlab{b}}).
\newblock {Full-bandwidth Transformer}.
\newblock \textit{arXiv preprint arXiv:2608.08888}.
\newline\urlprefix\url{https://arxiv.org/abs/2608.08888v2}

\bibitem[{{WeChat AI Team}(2026{\natexlab{a}})}]{wechat2026hiddenatscale}
\text{{WeChat AI Team}} (2026{\natexlab{a}}).
\newblock {Hidden Decoding at Scale: Latent Computation Scaling for Large
  Language Models}.
\newblock \textit{arXiv preprint arXiv:2607.08186}.
\newline\urlprefix\url{https://arxiv.org/abs/2607.08186v1}

\bibitem[{{WeChat AI Team}(2026{\natexlab{b}})}]{wechat2026hidden}
\text{{WeChat AI Team}} (2026{\natexlab{b}}).
\newblock {Hidden Decoding: Scaling Sequence Length in Pretraining}.
\newblock WeLM Blog.
\newline\urlprefix\url{https://welm.weixin.qq.com/en/posts/hidden_decoding/}

\bibitem[{Wu et~al.(2025{\natexlab{a}})Wu, Chen, Luo, Yan, Yu, Xia, Zhang,
  Zhan, Zhong, Zhou, Qiao and Bin}]{wu2025plt}
\text{Wu, B.}, \text{Chen, M.}, \text{Luo, X.}, \text{Yan, S.}, \text{Yu, Q.},
  \text{Xia, F.}, \text{Zhang, T.}, \text{Zhan, H.}, \text{Zhong, Z.},
  \text{Zhou, X.}, \text{Qiao, S.} and \text{Bin, X.} (2025{\natexlab{a}}).
\newblock {Parallel Loop Transformer for Efficient Test-Time Computation
  Scaling}.
\newblock \textit{arXiv preprint arXiv:2510.24824}.

\bibitem[{Wu et~al.(2025{\natexlab{b}})Wu, Yan, Zhang, Lu, Zeng, Wang and
  Zhou}]{wu2025phd}
\text{Wu, B.}, \text{Yan, S.}, \text{Zhang, S.}, \text{Lu, J.}, \text{Zeng,
  Y.}, \text{Wang, Y.} and \text{Zhou, X.} (2025{\natexlab{b}}).
\newblock {Efficient Pretraining Length Scaling}.
\newblock \textit{arXiv preprint arXiv:2504.14992}.
\newline\urlprefix\url{https://arxiv.org/abs/2504.14992v2}

\bibitem[{Xiong et~al.(2026{\natexlab{a}})Xiong, Chen, Chen, Su, Yang, Luo and
  Liu}]{xiong2026alf}
\text{Xiong, X.}, \text{Chen, S.}, \text{Chen, M.}, \text{Su, Y.}, \text{Yang,
  Z.}, \text{Luo, P.} and \text{Liu, X.} (2026{\natexlab{a}}).
\newblock {Attention Latent Feedback}.
\newblock \textit{arXiv preprint arXiv:2611.31154}.
\newline\urlprefix\url{https://arxiv.org/abs/2611.31154v2}

\bibitem[{Xiong et~al.(2026{\natexlab{b}})Xiong, Chen, Shao, Su, Jin, Luo, Yang
  and Liu}]{xiong2026truncate}
\text{Xiong, X.}, \text{Chen, S.}, \text{Shao, Z.}, \text{Su, Y.}, \text{Jin,
  W.}, \text{Luo, P.}, \text{Yang, Z.} and \text{Liu, X.} (2026{\natexlab{b}}).
\newblock {Truncate or Not? A Scaling Study of Looped Transformers with
  Truncated Backpropagation}.
\newblock \textit{arXiv preprint arXiv:2610.26030}.
\newline\urlprefix\url{https://arxiv.org/abs/2610.26030v2}

\bibitem[{Yin et~al.(2026)Yin, Jin, Pan, Yang, Xia, Pai, Hu, Zhang, Zhao, Zhao,
  Xu, Li, Wang, McAuley and Wang}]{yin2026localbranch}
\text{Yin, Y.}, \text{Jin, M.}, \text{Pan, J.}, \text{Yang, C.}, \text{Xia,
  Z.}, \text{Pai, D.}, \text{Hu, S.}, \text{Zhang, Z.}, \text{Zhao, C.},
  \text{Zhao, J.}, \text{Xu, W.}, \text{Li, R.}, \text{Wang, X.~E.},
  \text{McAuley, J.} and \text{Wang, Z.} (2026).
\newblock {Efficient and Trainable Language Model Test-Time Scaling via Local
  Branch Routing}.
\newblock \textit{arXiv preprint arXiv:2606.25354}.
\newline\urlprefix\url{https://arxiv.org/abs/2606.25354v2}

\bibitem[{Zelikman et~al.(2024)Zelikman, Harik, Shao, Jayasiri, Haber and
  Goodman}]{zelikman2024quietstar}
\text{Zelikman, E.}, \text{Harik, G.}, \text{Shao, Y.}, \text{Jayasiri, V.},
  \text{Haber, N.} and \text{Goodman, N.~D.} (2024).
\newblock {Quiet-STaR: Language Models Can Teach Themselves to Think Before
  Speaking}.
\newblock \textit{arXiv preprint arXiv:2403.09629}.

\bibitem[{Zeng et~al.(2025)Zeng, Song, Huang, Wang, Li, He, Wang, Li and
  Lin}]{zeng2025ponderlm}
\text{Zeng, B.}, \text{Song, S.}, \text{Huang, S.}, \text{Wang, Y.}, \text{Li,
  H.}, \text{He, Z.}, \text{Wang, X.}, \text{Li, Z.} and \text{Lin, Z.} (2025).
\newblock {PonderLM: Pretraining Language Models to Ponder in Continuous
  Space}.
\newblock \textit{arXiv preprint arXiv:2505.20674}.
\newline\urlprefix\url{https://arxiv.org/abs/2505.20674v3}

\bibitem[{Zhang and Nanda(2024)}]{zhang2024patching}
\text{Zhang, F.} and \text{Nanda, N.} (2024).
\newblock Towards best practices of activation patching in language models:
  Metrics and methods.
\newblock In \textit{International Conference on Learning Representations}.
\newline\urlprefix\url{https://arxiv.org/abs/2309.16042}

\bibitem[{Zhang et~al.(2025)Zhang, He, Yan, Shen, Zhao, Wang, Shen and
  Wang}]{zhang2025softthinking}
\text{Zhang, Z.}, \text{He, X.}, \text{Yan, W.}, \text{Shen, A.}, \text{Zhao,
  C.}, \text{Wang, S.}, \text{Shen, Y.} and \text{Wang, X.~E.} (2025).
\newblock {Soft Thinking: Unlocking the Reasoning Potential of LLMs in
  Continuous Concept Space}.
\newblock \textit{arXiv preprint arXiv:2505.15778}.

\bibitem[{Zhu et~al.(2025)Zhu, Wang, Hua, Zhang, Li, Que, Wei, Wen, Yin, Xing,
  Li, Shi, Ma, Li, Kergan, Smith, Qu, Hui, Wu, Min, Huang, Zhou, Ye, Liu, Yang,
  Shi, Lin, Zhao, Cai, Zhang, Huang, Bengio and Eshraghian}]{zhu2025ouro}
\text{Zhu, R.-J.}, \text{Wang, Z.}, \text{Hua, K.}, \text{Zhang, T.}, \text{Li,
  Z.}, \text{Que, H.}, \text{Wei, B.}, \text{Wen, Z.}, \text{Yin, F.},
  \text{Xing, H.}, \text{Li, L.}, \text{Shi, J.}, \text{Ma, K.}, \text{Li, S.},
  \text{Kergan, T.}, \text{Smith, A.}, \text{Qu, X.}, \text{Hui, M.}, \text{Wu,
  B.}, \text{Min, Q.}, \text{Huang, H.}, \text{Zhou, X.}, \text{Ye, W.},
  \text{Liu, J.}, \text{Yang, J.}, \text{Shi, Y.}, \text{Lin, C.}, \text{Zhao,
  E.}, \text{Cai, T.}, \text{Zhang, G.}, \text{Huang, W.}, \text{Bengio, Y.}
  and \text{Eshraghian, J.} (2025).
\newblock {Scaling Latent Reasoning via Looped Language Models}.
\newblock \textit{arXiv preprint arXiv:2510.25741}.
\newline\urlprefix\url{https://arxiv.org/abs/2510.25741v6}

\end{thebibliography}

\clearpage
\appendix
\addtocontents{toc}{\protect\setcounter{tocdepth}{2}}
\appendixcontents
\clearpage
\section{Model and Training Details}
\label{app:setup}

We describe the shared training procedure first, followed by the settings for Qwen fine-tuning, dense pretraining and MoE pretraining.
\Cref{app:evaluation,app:kv} detail the evaluation protocols and resource estimates.

\paragraph{Refiner normalization.}
We normalize $h_t$ and $u_t$ separately before fusion (Eqs.~\eqref{eq:fusion-gate} and~\eqref{eq:gated-fusion}).
The two RMSNorm layers have independent learned scales in Qwen and MoE and no learned scale in the dense models.
We initialize the bias of the current-state fusion gate to $-1$.

\paragraph{Parallel training and gradients.}
Each foresight query attends to its own hypothetical key and the observed prefix, so we can train all positions in parallel.
Once the model selects the candidates, the mixture is differentiable with respect to their probabilities and embeddings.
For $K>1$, the NTP loss can therefore update the draft logits through the mixture weights.
Even without auxiliary supervision, its gradients flow through the refiner and the foresight pass.
We compute the foresight loss only for valid pairs of targets in the same document.

\subsection{Qwen supervised fine-tuning}
\label{app:qwen-setup}

\paragraph{Backbone.}
All three variants start from the same \href{https://huggingface.co/Qwen/Qwen3.5-2B-Base}{Qwen3.5-2B-Base} checkpoint.
The text backbone combines 18 GatedDeltaNet layers with six full-attention layers. Its hidden and feedforward widths are 2,048 and 6,144, respectively.
Full-attention layers use eight query heads and two KV heads of dimension 256.
GatedDeltaNet uses 16 key and value heads of dimension 128 and convolutions with kernel size 4.
The vocabulary contains 248,320 tokens.
We retain the tied embedding and output head and fine-tune all text-model parameters.
We exclude the native MTP modules from all three variants.
Qwen and \qwenshared{} each have 1.882B parameters, compared with 1.906B for \method{}.

\paragraph{Shared memory and refinement.}
The first pass updates the backbone's attention KV and GatedDeltaNet recurrent state.
Both \qwenshared{} and \method{} read this memory on their second pass.
\method{} selects one token per group of 32 vocabulary entries by taking the highest logit in each group.
We keep the 128 highest-scoring tokens among these candidates and renormalize their probabilities to form the soft draft.
The foresight pass temporarily updates the recurrent state at each position.
We discard this update before processing the next observed token.
The refiner reuses two GatedDeltaNet layers (2 and 6) followed by one full-attention layer (4).
It reads the draft pass's memory without updating it and applies causal convolutions to its own queries in the GatedDeltaNet layers.
After the refiner's final normalization, we apply the previous-state residual in Eq.~\eqref{eq:previous-state} with independent RMSNorm scales and a width-192 SwiGLU bottleneck.
We initialize its output projection to zero and mask the entire residual at document and sequence boundaries.

\paragraph{Data and supervision.}
We use 3.44M records containing 6.0B nonpadding input tokens and 5.77B supervised next-token targets.
Plain text accounts for roughly 70\% of the input tokens and instruction-tuning data for the remaining 30\%.
All variants share the same records, data order, validation split and next-token target masks.
We retain complete records up to 32,768 tokens.
For documents, we train on all valid next-token targets.
For conversations, we apply the Qwen template and supervise the selected assistant reasoning, response and end-of-message tokens.
User, system and tool messages provide context.
The foresight target is shifted one token beyond the main target and is restricted to valid positions within the same supervised span and document.

\paragraph{Optimization and validation.}
We train for one epoch (26,842 optimizer updates) with 128 records per update.
We use AdamW with $\beta=(0.9,0.95)$, $\epsilon=10^{-8}$, zero weight decay and gradient clipping at 1.
The peak learning rate is $2\times10^{-5}$ for backbone parameters and $10^{-4}$ for the added parameters.
Both learning rates warm up over the first 5\% of input tokens and then decay to 10\% of their peaks on a cosine schedule.
Parameters are FP32 with BF16 computation.
We train \method{} with Eq.~\eqref{eq:loss} and the controls with the same next-token targets.
All variants use initialization seed 42.
We evaluate the final weights on downstream tasks.
On the full validation split, next-token NLL is 1.25834 for Qwen, 1.25848 for \qwenshared{} and 1.25511 for \method{}.
For the comparisons in \Cref{app:readouts}, we keep positions where the previous forecast and the current prediction share a valid target.

\subsection{Dense HRM-Text models}
\label{app:hrm-setup}

\paragraph{Recurrent architecture.}
The low- and high-level HRM stacks contain $n_L$ and $n_H$ Transformer blocks, respectively.
Let $\mathcal T_L$ and $\mathcal T_H$ denote the two stacks, including their final RMS normalization.
Each cycle $c$ updates the low-level state $c_L=3$ times and the high-level state once.
Omitting the attention history and position arguments, we write these updates as
\begin{align}
z^L_{c,j} &= \mathcal T_L\!\left(z^L_{c,j-1}+z^H_{c-1}\right),\qquad j=1,\ldots,c_L,\\
z^H_c &= \mathcal T_H\!\left(z^H_{c-1}+z^L_{c,c_L}\right).
\label{eq:hrm-cycle}
\end{align}
For $c>1$, $z^L_{c,0}=z^L_{c-1,c_L}$. Each cycle applies $c_Ln_L+n_H$ blocks with shared weights.
HRM runs two cycles, while \hrmtwo{} runs four with independent attention histories.
\hrmshared{} also runs four cycles, but cycles 3 and 4 read the histories of cycles 1 and 2.
At 1.2B, \method{} uses two cycles per pass.

The draft pass starts with $z^H_0=E(x_t)$ and a fixed initialization vector for $z^L_{1,0}$.
Its final high-level state is $h_t$. The foresight pass starts with $z^H_0=a_t$ and initializes
$z^L_{1,0}$ from the draft pass's final low-level state for the same prediction. For each
new token, the draft pass resets its low-level state to the fixed initialization vector.
Foresight queries attend to the observed prefix and their own temporary keys, as in \Cref{fig:attention}b.

\paragraph{Refiner.}
The dense refiner uses a stack of $n_R$ causal blocks $\mathcal B_{\phi_i}$ with parameters independent of the backbone.
We apply the stack $r$ times with tied weights and feed $r_t$ directly to the shared output head.
\begin{equation}
r_{1:T}
=\left(\mathcal B_{\phi_{n_R}}\circ\cdots\circ\mathcal B_{\phi_1}\right)^{\circ r}
\!\left(\tilde h_{1:T}\right).
\label{eq:refiner-stack}
\end{equation}
Each application in Eq.~\eqref{eq:causal-refinement} retains its own KV history built from the fused states.
The $r$ repetitions thus share $n_R$ sets of weights but retain $\rho=rn_R$ distinct KV banks.

The foresight input uses a soft mixture of the vocabulary-wide top $K=128$ token embeddings.
The 1.2B \method{} model uses a three-layer refiner applied twice with tied weights.
All 1.2B variants use 12-head multi-head attention and a SwiGLU intermediate width of 4,096.
The 246M ablation uses ten attention heads and a SwiGLU intermediate width of 2,048.
\method{} uses $\lambda_{\mathrm{draft}}=0$ and $\lambda_{\mathrm{foresight}}=0.2$. \Cref{app:small} gives the 246M loss ablation.

\paragraph{Data.}
We use the cleaned HRM-Text mixture with its released sampler and tokenizer.\footnote{\href{https://huggingface.co/datasets/sapientinc/HRM-Text-data-io-cleaned-20260515/tree/f033bc0e1a81634385093afc60445a52a7ade64a}{Cleaned HRM-Text data};
\href{https://github.com/sapientinc/data_io/tree/c82cd5f66459c5e66709e8430eccf8daecd0ca7d}{released sampler and tokenizer}.}
Including examples repeated by the sampler, each epoch contains 14.92B input tokens and 6.40B supervised response tokens before packing.
We train the 1.2B models for four epochs (59.7B input tokens) and the 246M models for one.

\paragraph{Optimization.}
\Cref{tab:recipe} compares our two scales with the published HRM-Text 1B recipe
\citep[Section~4 and the \href{https://github.com/sapientinc/HRM-Text/tree/aaa948ea674fd84b7bc455c9cfb455ecfefdf914/config}{released configuration}]{wang2026hrmtext}.
The 1.2B runs use BF16. At both scales, we use AdamATan2 with $(\beta_1,\beta_2)=(0.9,0.95)$, weight decay 0.1 and linear warmup to a constant learning rate.
We maintain an \ac{EMA} of the weights with decay 0.9999.
The global batch size counts packed input-token slots per update.
We use causal attention throughout, whereas the published recipe uses a PrefixLM mask.
\hrmtwo{}, \hrmshared{} and \method{} use full backpropagation from the first update.
HRM follows the published schedule, extending backpropagation from two to five module applications without changing the forward pass.

\begin{table}[!htbp]
\centering
\caption{\textbf{Dense-model training configurations.}
The columns give the published HRM-Text recipe, our main comparison and the auxiliary-loss study.
All use a 4,096-token context, a vocabulary of 65,536 tokens, response-only supervision, AdamATan2 and an EMA of the weights with decay 0.9999.}
\label{tab:recipe}
\small
\setlength{\tabcolsep}{5pt}
\begin{tabular}{@{}lccc@{}}
\toprule
\tablehead{Setting} & \tablehead{HRM-Text 1B} & \tablehead{Ours, 1.2B} & \tablehead{\method{}, 246M} \\
\midrule
Width (HRM / \method{}) & 1536 & 1536 / 1440 & 760 \\
High/low stack depths & 16 / 16 & 18 / 15 & 8 / 8 \\
Attention mask & PrefixLM & Causal & Causal \\
Backpropagation & $2\to5$ modules & Full (HRM: $2\to5$) & Full \\
Sampler epochs & 4 & 4 & 1 \\
Input tokens & $\sim$60B & 59.7B & 14.9B \\
Optimizer updates & -- & 304,578 & 114,274 \\
Global batch (token slots) & 196,608 & 196,608 & 131,072 \\
Learning rate & $2.2\times10^{-4}$ & $2.2\times10^{-4}$ & $3\times10^{-4}$ \\
Warmup updates & 2,000 & 2,000 & 750 \\
Gradient clipping & -- & none & none \\
\bottomrule
\end{tabular}
\end{table}

\subsection{Marin MoE pretraining}
\label{app:moe-setup}

\paragraph{Backbone and variants.}
We implement the MoE backbone in Marin,\footnote{\href{https://github.com/marin-community/marin/tree/8577d258214dd0dcb992c04458ee4eb10496d4e5}{Marin implementation}.}
with eight layers, hidden width 768, six query heads and one KV head of dimension 128.
The model's latent dimension and the intermediate width of each expert are both 384.
MoE and \moeshared{} use 384 routed experts per layer, compared with 383 for \method{}.
All use top-8 routing and two shared experts per layer.
Attention uses a 2,048-token sliding window, with global attention every fourth layer.
The backbone also uses kernel-4 short convolutions and a vocabulary of 128,256 tokens.
MoE and \moeshared{} each have 1.5918B parameters, compared with 1.5923B for \method{}.

\paragraph{Draft selection and refinement.}
The foresight input is a projection of the draft state gated by a soft draft-embedding mixture (Eq.~\eqref{eq:foresight-input}).
As in Qwen, we select the highest-logit token from each group of 32 vocabulary entries, then keep the top 128 among those selected.
We average their embeddings using the renormalized draft probabilities.
The foresight pass reads prefix KV and the recent prefix inputs required by the backbone's short convolutions.
To process $\tilde h_t$, the refiner reuses backbone layers 2, 6 and 4 and their prefix KV, with indices counted from one.
This sequence contains two sliding-window layers followed by a global-attention layer.
Refinement adds no separate layer weights or attention KV banks.
We apply the backbone's final normalization and gating to the outputs of both passes and the refiner, obtaining $h_t$, $u_t$ and $r_t$, respectively.
The foresight loss excludes targets outside the current document or window.

\paragraph{Previous-state update.}
The residual in Eq.~\eqref{eq:previous-state} updates $r_t$ just before the output head.
We look up $E(x_t)$ in the shared embedding table and use independent learned scales for the three RMSNorm layers in $s_t$.
At hidden width $d=768$, the bias-free projections $W_1,W_2\in\mathbb R^{192\times3d}$ and
$W_o\in\mathbb R^{d\times192}$ give a width-192 SwiGLU bottleneck. We initialize $W_o$ to zero.
During training we shift the raw foresight states by one token.
We mask the entire residual when adjacent positions are invalid or cross a document, segment or training-window boundary.
At these boundaries the output of $R$ equals $r_t$. Gradients flow through the carried state.
\Cref{app:reuse-placement} compares the two residual placements, and \Cref{app:multiple-streams} describes the multiple-stream variant.

\paragraph{Data and numerical precision.}
We train on the filtered subset of Dolma~3 Mix described in \Cref{sec:setup}.
We use JAX 0.11.1, store parameters in FP32 and compute in BF16.
We train for 11,420 updates with a global batch of 1,024 sequences of 4,096 tokens, totaling 47.9B input-token slots.
We use seed 0 for the data order in all models and for initialization in the main comparison.

\paragraph{Optimization and validation.}
With MuonH, the learning rate peaks at 0.0158 for Muon updates and 0.00365 for Adam updates.
Both warm up over the first 1\% of updates and decay linearly to 5\% of their peaks at the final update.
We use weight decay 0.1, with 0.02 for gates and routers, z-loss weight $10^{-4}$ and no gradient clipping.
\method{} uses $\lambda_{\mathrm{draft}}=0$ and $\lambda_{\mathrm{foresight}}=0.2$.
Validation NLL, defined in \Cref{app:moe-eval}, ends at 2.0577 for MoE, 2.0265 for \moeshared{} and 2.0276 for \method{}.

\FloatBarrier
\section{Evaluation Protocols}
\label{app:evaluation}

On the same 22 benchmarks, we score generated answers for Qwen and HRM-Text and measure the likelihood of reference continuations for MoE.

\subsection{Qwen fine-tuning evaluation}
\label{app:qwen-eval}

\paragraph{Prompts and generation.}
After 26,842 updates, we evaluate all three variants with the same zero-shot prompts in the native Qwen chat template.
We disable native thinking and decode greedily for up to 2,048 new tokens, subject to a total context limit of 32,768 tokens.
We request an option letter for multiple-choice tasks, a direct answer for question answering, the next word for LAMBADA and a boxed final answer for math tasks and BBH.
Models may include a derivation in the response.
Generation ends at the native end-of-message or end-of-text token.

\paragraph{Task scores and aggregation.}
For multiple-choice tasks, we score the generated option letter.
For question answering, we require an exact match to a canonical reference after normalizing case, punctuation and articles.
We compare numerical answers by value and check extracted answers for symbolic equivalence on MATH and MATH500.
LAMBADA requires an exact next-word match.
We compute accuracy as the fraction of questions answered correctly in each task, pooling all evaluated questions for BBH.
Knowledge, contextual understanding, general reasoning and quantitative reasoning contain 7, 4, 4 and 7 tasks, respectively (\Cref{tab:qwen-full}).
Each task has equal weight in its domain mean and in the overall mean.

\subsection{HRM-Text benchmarks and scoring}
\label{app:benchmarks}

\paragraph{Models and tasks.}
We evaluate all four 1.2B models using their seed-0 EMA weights at the end of epoch four (update 304,578).
\Cref{tab:eval-suites} summarizes the main 22-task comparison and the eight-task HRM-Text Suite.
We use the eight-task suite alone for the 246M ablation and apply the same scoring rules to all models within each comparison.

\begin{table}[!htbp]
\centering
\caption{\textbf{HRM-Text evaluation suites.}
We report the eight-task suite separately from the 22-task comparison.
The 246M ablation uses only the suite, with a different metric for BoolQ.}
\label{tab:eval-suites}
\small
\setlength{\tabcolsep}{5pt}
\begin{tabular}{@{}lll@{}}
\toprule
\tablehead{Comparison} & \tablehead{Tasks} & \tablehead{BoolQ} \\
\midrule
1.2B, main comparison & 22 & Excluded \\
1.2B, HRM-Text Suite & 8 & F1 \\
246M, auxiliary losses & 8 & Accuracy \\
\bottomrule
\end{tabular}
\end{table}

\paragraph{Prompts and decoding.}
For the 1.2B models, we specify the task and answer format for the seven knowledge tasks, BoolQ, HellaSwag, Winogrande and CS Algorithms.
We use chain-of-thought conditioning for math tasks and the benchmark prompts for the remaining question-answering and completion tasks.
All models receive the same prompt within each task and use greedy decoding.
ARC-Easy, ARC-C, MMLU, HellaSwag, Winogrande and BoolQ use a 4,096-token context limit and generate one answer token.
For all other tasks, the prompt and generated response share a 3,072-token total context budget.
Generation ends at the response terminator or when the remaining context budget is exhausted.

\paragraph{Task metrics.}
For WebQuestions, we take the highest token-level F1 across reference answers.
We use F1 against the canonical reference for other extractive and closed-book QA tasks and report F1 for DROP.
MMLU weights its 57 subjects equally.
BoolQ enters only the HRM-Text Suite. We use macro-F1 at 1.2B and accuracy with half credit for invalid binary answers at 246M.
For BBH, we average subtask accuracies equally under zero-shot chain-of-thought conditioning \citep{suzgun2022bbh}.
BBH counts as one task in both the general reasoning mean and the overall mean.

LAMBADA scores the complete extracted answer after stripping surrounding ASCII punctuation
and Unicode quotation marks and collapsing whitespace. The scorer preserves case, internal
punctuation and all answer words.
We map task scores to a 0--100 scale and report unweighted task averages, retaining the accuracy or F1 metric of each task.

\paragraph{CS Algorithms scoring.}
CS Algorithms tests balanced-bracket validity and longest common subsequence length \citep{bigbench_cs_algorithms}.
Its scorer accepts equivalent Boolean labels and numeric forms.

\FloatBarrier

\subsection{Marin MoE evaluation}
\label{app:moe-eval}

\paragraph{Validation loss.}
We compute next-token NLL separately for Common Crawl, Wikipedia, FineMath, scientific PDFs, arXiv and Stack-Edu.
We also compute NLL over all validation tokens pooled across sources.
We average the seven estimates to obtain the validation loss
\begin{equation}
L_{\mathrm{val}}=\frac{1}{7}\left(L_{\mathrm{pooled}}+\sum_{s=1}^{6}L_s\right).
\label{eq:moe-macro-loss}
\end{equation}
Here $L_s$ denotes the mean NLL per token in source $s$ and $L_{\mathrm{pooled}}$ weights each source by its token count.
The evaluation loss excludes z-loss and the foresight auxiliary loss.

\paragraph{Downstream tasks and aggregation.}
We evaluate the final weights of MoE, \moeshared{} and \method{} after 11,420 updates with seed 0, without weight averaging.
The ablation and multiple-stream comparisons in \Cref{app:reuse-placement,app:multiple-streams} follow the same scoring protocol.
All models use the same tokenizer, a 4,096-token context limit and FP32 full-prefix scoring.
We evaluate 22 text benchmarks (\Cref{tab:marin-post-full}).
We use fixed per-task sample counts, including 10,000 TriviaQA examples and 9,535 DROP examples.

For each task $j$, we compute mean NLL $L_j$ over the tokens in the reference answer, solution or continuation.
We exclude demonstrations and question text.
For a domain or suite of $T$ tasks, we report perplexity as $\exp(T^{-1}\sum_{j=1}^{T}L_j)$.
This gives each task the same weight regardless of its number of target tokens.

\paragraph{Prompting.}
We use 25 demonstrations for ARC-C and 10 for HellaSwag, ARC-Easy, QA Wikidata and CS Algorithms.
TriviaQA, Natural Questions, WebQuestions, MMLU, Winogrande, SVAMP, ASDiv, MAWPS and GSM8K each use five demonstrations.
We use four for MATH and MATH500, three for SQuAD v2, TyDiQA GoldP and DROP, one for CoQA and none for LAMBADA.
BBH uses its fixed chain-of-thought demonstrations.

\paragraph{Training trajectories.}
\Cref{fig:moe-training} tracks next-token cross-entropy at the final output head on pretraining batches for all three models.
The curves exclude auxiliary losses.
We average step-level losses over 20-update windows and smooth the means with EMA decay 0.9.
The late-training panel covers 44--48B input tokens.

\FloatBarrier
\Needspace{9\baselineskip}
\section{Resource Accounting}
\label{app:kv}

A layer can contribute computation to the current prediction without storing KV for later tokens.
We therefore count layer applications and persistent KV banks separately.

\subsection{Qwen models}
\label{app:qwen-kv}
All three Qwen variants retain the original six full-attention KV banks.
The second pass in \qwenshared{} and the foresight pass and refiner in \method{} read these banks without appending another attention history.
GatedDeltaNet layers additionally carry their recurrent and short-convolution state.
\method{} keeps a separate query-convolution buffer for each reused GatedDeltaNet layer in the refiner and carries one 2,048-dimensional foresight vector between predictions.
We account for these constant-size states separately from the six attention banks.

Qwen applies 24 backbone layers per prediction, and \qwenshared{} applies the same stack twice.
\method{} makes two 24-layer passes and reuses three layers for refinement.
These counts include read-only applications, which omit key and value updates.
The foresight and refinement projections add 23.74M parameters, including 2.76M in the previous-state residual.

\subsection{Dense HRM-Text models}
\label{app:hrm-kv}

\paragraph{Block applications and persistent banks.}
Let $\ell$ count Transformer block applications per backbone pass and $\rho$ those in the refiner.
Each prediction requires a draft pass, a foresight pass and refinement, giving the following counts for dense \method{}.
\begin{equation}
N_{\mathrm{block}}=2\ell+\rho,
\qquad
N^{\method{}}_{\mathrm{KV}}=\ell+\rho.
\label{eq:compute-kv}
\end{equation}
The two passes share $\ell$ prefix banks, and the separate refiner retains $\rho$ additional banks.
Direct looping with independent histories retains one bank for each of its $2\ell$ backbone applications.

Each HRM cycle applies $c_Ln_L+n_H$ blocks (\Cref{app:hrm-setup}).
When all $c_H$ cycles maintain independent histories, each block application needs its own KV bank, even when applications share weights.
\begin{equation}
N^{\mathrm{HRM}}_{\mathrm{KV}} = c_H\,(c_L n_L + n_H).
\end{equation}
With $c$ cycles per pass, \method{} retains the prefix and refiner banks.
\begin{equation}
N^{\method{}}_{\mathrm{KV}} = c\,(c_L n_L + n_H) + r\,n_R.
\label{eq:kv-banks}
\end{equation}
Here $n_R$ is the number of refiner layers and $r$ the number of times we apply the stack.
Thus $\ell=c(c_Ln_L+n_H)$ and $\rho=rn_R$ in Eq.~\eqref{eq:compute-kv}.
A tied refiner applied twice needs two banks per layer. In \hrmshared{},
cycles 3 and 4 read the banks written by cycles 1 and 2, respectively, without retaining new histories.
It therefore keeps half as many banks as \hrmtwo{}.

Consider a batch of $n_{\mathrm{seq}}$ sequences of cached length $T$.
If each bank has $n_{\mathrm{KV}}$ heads of dimension $d_h$ and uses $b$ bytes per value, the persistent KV payload is
\begin{equation}
M_{\mathrm{KV}} = 2\,n_{\mathrm{seq}}\,T\,N_{\mathrm{KV}}\,n_{\mathrm{KV}}\,d_h\,b,
\end{equation}
where the factor two counts keys and values. When banks differ in head count, head dimension or precision, their byte counts
must be summed separately. Temporary foresight KV is excluded from this persistent payload.

\paragraph{Forward FLOPs.}
\label{app:hrm-flops}
We count matrix-multiplication FLOPs for one decoded token at $T=4096$ observed prefix positions, including
the current input. A multiply-add counts as two FLOPs. Let $d$ be hidden width, $f=4096$ the SwiGLU width,
$V=65{,}536$ the vocabulary size, and $K=128$ the number of draft embeddings in the mixture.
An HRM block contains five $d\times d$ attention projections (gate, query, key, value and output), three
SwiGLU projections, and two attention matrix products. Its cost for a query attending to $T$ keys is $C(d,T)=10d^2+6df+4Td$.
The HRM controls apply $n_{\mathrm{app}}$ blocks and one vocabulary readout.
In \method{}, each foresight query attends to $T$ prefix positions and its own key.
Using the block counts in Eq.~\eqref{eq:compute-kv}, we obtain
\begin{align}
\mathcal F_{\mathrm{HRM}} &= n_{\mathrm{app}}C(d,T)+2dV,\\
\mathcal F_{\method{}} &= \ell\bigl[C(d,T)+C(d,T+1)\bigr]+\rho C(d,T)\nonumber\\
&\quad +10d^2+4dV+2Kd.
\end{align}
The last three terms account for the input and fusion projections, the draft and final readouts, and the weighted embedding mixture, respectively.
Each application of the refiner contributes to the cost even when its parameters are shared.
The read-only cycles in \hrmshared{} compute the same gate, query, key and value projections as \hrmtwo{}, giving equal estimated forward FLOPs.
Normalization, rotary operations, activations, softmax and
top-$K$ selection are omitted. These estimates exclude prefill, cache movement and training-only
auxiliary readouts. \Cref{tab:cost} gives the costs and KV counts.

\begin{table}[!htbp]
\centering
\caption{\textbf{Dense-model parameters, computation and KV.} Both \hrmtwo{} and \hrmshared{} run four cycles. Only \hrmtwo{} doubles HRM's persistent KV. Forward FLOPs are estimated per decoded token at a 4,096-token prefix. KV payloads are normalized to HRM at a common batch size, length and precision (\Cref{app:hrm-flops}).}
\label{tab:cost}
\small
\setlength{\tabcolsep}{5pt}
\begin{tabular}{@{}lrrrrrr@{}}
\toprule
\tablehead{Model} & \tablehead{\shortstack{Parameters\\(M)}} & \tablehead{Width} & \tablehead{\shortstack{Block\\applications}} & \tablehead{KV banks} & \tablehead{\shortstack{FLOPs/token\\(G)}} & \tablehead{KV ratio} \\
\midrule
HRM & 1213.5 & 1536 & 126 & 126 & 11.10 & 1.000 \\
\hrmtwo{} & 1213.5 & 1536 & 252 & 252 & 22.00 & 2.000 \\
\hrmshared{} & 1213.5 & 1536 & 252 & 126 & 22.00 & 1.000 \\
\method{} & 1209.4 & 1440 & 258 & 132 & 20.97 & \textbf{0.982} \\
\bottomrule
\end{tabular}
\end{table}

The number of banks alone does not determine the cache size.
At 1.2B, \method{} retains 126 prefix banks and six refiner banks.
Each stores keys and values of width 1,440, compared with 1,536 in HRM.
Its persistent KV payload is therefore $(132\times 1{,}440)/(126\times 1{,}536)\approx 0.982$ times that of HRM, or 49.1\% of the payload of \hrmtwo{} (\Cref{fig:teaser}c).

\subsection{Marin MoE models}
\label{app:moe-kv}
All three MoE models retain one KV bank per backbone layer, for eight banks in total.
\moeshared{} reads those banks on its second pass.
In \method{}, the refiner reuses the prefix KV of backbone layers 2, 6 and 4.
The foresight pass discards its temporary KV after each prediction.

The post-refinement residual in \method{} adds 1.03M parameters and 2.06M projection FLOPs per token.
The two backbone passes and refinement use $8+8+3$ block applications.
Carrying the forecast between decoding steps requires one 768-dimensional vector per sequence.
We account for this vector and Marin's short-convolution state separately from the persistent attention KV.

\FloatBarrier
\Needspace{15\baselineskip}
\section{Full Qwen Fine-Tuning Results}
\label{app:qwen-results}

\begingroup
\setlength{\LTpost}{0pt}
\begingroup
\small
\renewcommand{\arraystretch}{0.87}
\setlength{\tabcolsep}{4pt}
\setlength{\LTcapwidth}{\linewidth}
\begin{longtable}{@{}>{\raggedright\arraybackslash}p{.30\linewidth}*{4}{>{\raggedleft\arraybackslash}p{.13\linewidth}}@{}}
\caption{\textbf{Task accuracy after SFT.} We use greedy decoding with a limit of 2,048 new tokens and native thinking disabled. Each task contributes equally to the mean (\Cref{app:qwen-eval}).}\label{tab:qwen-full}\\
\toprule
\tablehead{Benchmark} & \tablehead{$N$} & \tablehead{Qwen} & \tablehead{\qwenshared{}} & \tablehead{\method{}} \\
\midrule
\endfirsthead
\multicolumn{5}{@{}l}{\tablehead{Table~\ref{tab:qwen-full} (continued)}}\\
\toprule
\tablehead{Benchmark} & \tablehead{$N$} & \tablehead{Qwen} & \tablehead{\qwenshared{}} & \tablehead{\method{}} \\
\midrule
\endhead
\bottomrule
\endfoot
\multicolumn{5}{@{}l}{\tablegroup{Knowledge recall and application}} \\*
WebQuestions & 2,032 & 4.48 & \textbf{5.36} & 4.18 \\
TriviaQA & 10,000 & 14.66 & 15.29 & \textbf{15.60} \\
Natural Questions & 3,610 & 3.91 & \textbf{4.13} & 3.66 \\
QA Wikidata & 10,000 & 41.41 & 43.41 & \textbf{46.60} \\
ARC-Easy & 2,376 & 86.66 & \textbf{87.08} & 86.66 \\
ARC-C & 1,172 & 76.19 & 77.65 & \textbf{78.07} \\
MMLU & 14,042 & 48.28 & \textbf{48.46} & 46.06 \\*
\tablegroup{Domain mean} & -- & 39.37 & \textbf{40.20} & 40.12 \\
\addlinespace[3pt]
\multicolumn{5}{@{}l}{\tablegroup{Contextual understanding}} \\*
SQuAD v2 & 5,928 & \textbf{51.92} & 51.37 & 50.94 \\
TyDiQA GoldP & 440 & 55.68 & \textbf{56.36} & 55.23 \\
CoQA & 7,983 & 43.00 & \textbf{44.38} & 42.69 \\
LAMBADA & 5,153 & 12.87 & 9.08 & \textbf{15.49} \\*
\tablegroup{Domain mean} & -- & 40.87 & 40.30 & \textbf{41.09} \\
\addlinespace[3pt]
\multicolumn{5}{@{}l}{\tablegroup{General reasoning and problem solving}} \\*
HellaSwag & 10,042 & 53.04 & 53.51 & \textbf{62.14} \\
Winogrande & 1,267 & \textbf{54.30} & 52.80 & 52.72 \\
CS Algorithms & 1,320 & \textbf{43.79} & 43.18 & 43.71 \\
BBH CoT & 6,511 & 45.38 & \textbf{45.51} & 44.20 \\*
\tablegroup{Domain mean} & -- & 49.13 & 48.75 & \textbf{50.69} \\
\addlinespace[3pt]
\multicolumn{5}{@{}l}{\tablegroup{Quantitative reasoning}} \\*
SVAMP & 300 & 79.67 & 75.00 & \textbf{82.00} \\
ASDiv & 2,305 & \textbf{83.21} & 82.30 & 82.39 \\
MAWPS & 1,772 & \textbf{91.42} & 84.42 & 89.28 \\
GSM8K & 1,319 & 67.85 & 67.55 & \textbf{72.25} \\
MATH & 5,000 & 58.28 & 57.18 & \textbf{61.66} \\
MATH500 & 500 & 59.60 & 60.00 & \textbf{61.40} \\
DROP & 9,535 & 19.59 & \textbf{19.96} & 19.54 \\*
\tablegroup{Domain mean} & -- & 65.66 & 63.77 & \textbf{66.93} \\*
\midrule
\tablegroup{22-task mean} & -- & 49.78 & 49.27 & \textbf{50.75} \\
\end{longtable}
\endgroup

\endgroup

\noindent
\begin{prosepanel}{.47\linewidth}
We omit each task or domain in turn and recompute the overall mean on the remaining tasks.
The lead over both baselines narrows most when we omit HellaSwag or the quantitative reasoning domain.
\end{prosepanel}\hfill
\begin{minipage}[t]{.50\linewidth}
\vspace{0pt}
\captionsetup{type=table,width=\linewidth,justification=raggedright}
\centering
\captionsetup{skip=4pt}
\caption{\textbf{Gains in mean SFT accuracy (pp).}}
\label{tab:qwen-robustness}
\small
\setlength{\tabcolsep}{0pt}
\begin{tabular*}{\linewidth}{@{\extracolsep{\fill}}lrr@{}}
\toprule
\tablehead{Omitted} & \tablehead{vs. Qwen} & \tablehead{vs. \qwenshared{}} \\
\midrule
One task & +0.58 to +1.12 & +1.14 to +1.66 \\
One domain & +0.83 to +1.13 & +0.69 to +2.20 \\

\bottomrule
\end{tabular*}

\end{minipage}\par

\FloatBarrier
\section{Full HRM-Text Results at 1.2B}
\label{app:full}

We detail the scores in \Cref{tab:hrm-main} and the training metrics in \Cref{fig:dense-training}.

\subsection{Task-level results}
\label{app:hrm-task-results}

\Cref{tab:hrm-full} gives the 22 task scores for HRM, \hrmtwo{}, \hrmshared{} and \method{}.
The HRM-Text Suite combines seven of these tasks (MMLU, ARC-C, HellaSwag, Winogrande, DROP, GSM8K and MATH) with BoolQ, shown separately.
We use the final EMA weights from epoch four and the scoring protocol in \Cref{app:benchmarks}.
We compute all means before rounding the task scores.

\begingroup
\small
\renewcommand{\arraystretch}{1.02}
\setlength{\tabcolsep}{4pt}
\setlength{\LTcapwidth}{\linewidth}
\begin{longtable}{@{}>{\raggedright\arraybackslash}p{.30\linewidth}*{4}{>{\raggedleft\arraybackslash}p{.13\linewidth}}@{}}
\caption{\textbf{Individual task scores after dense pretraining.} The four models use the same prompts and scoring rules (\Cref{app:benchmarks}). The 22-task mean excludes BoolQ, shown separately for the HRM-Text Suite. Bold marks the best score in each row.}\label{tab:hrm-full}\\
\toprule
\tablehead{Benchmark} & \tablehead{HRM} & \tablehead{\hrmtwo{}} & \tablehead{\hrmshared{}} & \tablehead{\method{}} \\
\midrule
\endfirsthead
\multicolumn{5}{@{}l}{\tablehead{Table~\ref{tab:hrm-full} (continued)}}\\
\toprule
\tablehead{Benchmark} & \tablehead{HRM} & \tablehead{\hrmtwo{}} & \tablehead{\hrmshared{}} & \tablehead{\method{}} \\
\midrule
\endhead
\bottomrule
\endfoot
\multicolumn{5}{@{}l}{\tablegroup{Knowledge recall and application}} \\*
WebQuestions & \textbf{19.07} & 18.64 & 17.89 & 18.99 \\
TriviaQA & 8.25 & 9.89 & \textbf{10.07} & 9.52 \\
Natural Questions & 6.51 & \textbf{8.16} & 6.50 & 7.59 \\
QA Wikidata & 41.56 & 38.90 & \textbf{44.92} & 42.78 \\
ARC-Easy & 82.70 & \textbf{84.97} & 82.70 & 83.12 \\
ARC-C & 74.57 & \textbf{76.11} & 74.32 & 74.06 \\
MMLU & 54.00 & \textbf{57.09} & 53.09 & 55.11 \\
\addlinespace[3pt]
\multicolumn{5}{@{}l}{\tablegroup{Contextual understanding}} \\*
SQuAD v2 & 79.24 & \textbf{82.29} & 81.12 & 81.93 \\
TyDiQA GoldP & 69.87 & 71.93 & 70.26 & \textbf{73.43} \\
CoQA & 29.79 & \textbf{37.96} & 32.78 & 35.20 \\
LAMBADA & 57.81 & 57.68 & \textbf{59.46} & 56.92 \\
\addlinespace[3pt]
\multicolumn{5}{@{}l}{\tablegroup{General reasoning and problem solving}} \\*
HellaSwag & 52.81 & 58.44 & 55.33 & \textbf{58.89} \\
Winogrande & 62.83 & 64.96 & \textbf{66.38} & 65.67 \\
CS Algorithms & 44.09 & 44.92 & 45.45 & \textbf{45.76} \\
BBH CoT & 5.26 & 5.84 & 7.59 & \textbf{7.98} \\
\addlinespace[3pt]
\multicolumn{5}{@{}l}{\tablegroup{Quantitative reasoning}} \\*
SVAMP & 81.67 & 84.33 & \textbf{85.00} & 84.33 \\
ASDiv & \textbf{83.43} & 81.65 & 82.91 & 82.26 \\
MAWPS & 89.67 & 90.58 & 90.52 & \textbf{90.74} \\
GSM8K & 76.88 & 81.50 & 81.80 & \textbf{82.11} \\
MATH & 53.08 & 55.14 & \textbf{55.38} & 54.58 \\
MATH500 & 52.40 & \textbf{55.20} & 54.60 & 54.60 \\
DROP & 62.72 & \textbf{66.01} & 63.97 & 64.59 \\
\midrule
\tablegroup{22-task mean} & 54.01 & \textbf{56.01} & 55.55 & 55.92 \\
\midrule
BoolQ & 80.48 & 82.42 & \textbf{82.82} & 81.54 \\
\end{longtable}
\endgroup

\subsection{Training diagnostics}
\label{app:dense-diagnostics}
\noindent
\begin{prosepanel}{.53\linewidth}
We measure next-token NLL and top-1 accuracy on supervised response tokens in the seed-0 training batches.
We include the end-of-sequence token and exclude prompts and padding. NLL excludes auxiliary losses.
We average both metrics over 1,000 updates and smooth the curves with EMA decay 0.9.
For exact-response accuracy we use 5,000-update means (\Cref{fig:dense-training-full}).
Each recorded update receives equal weight.
Training metrics use the weights at each update. Downstream evaluation uses the final EMA weights.
\end{prosepanel}\hfill
\begin{minipage}[t]{.435\linewidth}
\vspace{0pt}
\captionsetup{type=figure,width=\linewidth,justification=raggedright}
\centering
\includegraphics[width=\linewidth]{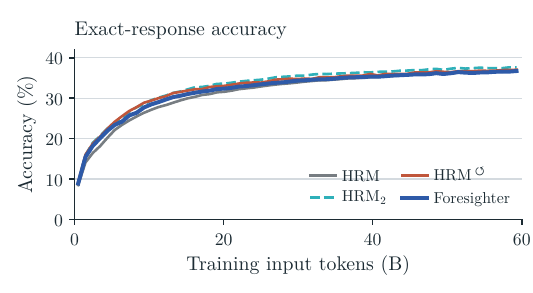}
\caption{\textbf{Exact-response accuracy at 1.2B.}
A response is correct only if all supervised tokens are correct under teacher forcing.}
\label{fig:dense-training-full}

\end{minipage}\par

For the gate statistics in \Cref{fig:dense-training}c, we pool all hidden channels and nonpadding positions in the batch, including both prompts and responses.
We estimate quantiles from a 1,024-bin histogram at each update and average them over 1,000-update windows.
After 55B tokens, the mean, median and 90th percentile average 0.102, 0.019 and 0.291, respectively.

\FloatBarrier
\Needspace{6\baselineskip}
\section{Additional MoE Results}
\label{app:moe-source-results}\nopagebreak

\subsection{Individual task performance}
\label{app:moe-downstream}

\Cref{tab:marin-post-full} breaks down the domain means in \Cref{tab:marin-downstream} by task.
The largest relative gain over \moeshared{} occurs in contextual understanding, where \method{} lowers perplexity on all four tasks, covering reading comprehension and passage completion.

\begingroup
\small
\renewcommand{\arraystretch}{1.02}
\setlength{\tabcolsep}{4pt}
\setlength{\LTcapwidth}{\linewidth}
\begin{longtable}{@{}>{\raggedright\arraybackslash}p{.30\linewidth}*{4}{>{\raggedleft\arraybackslash}p{.13\linewidth}}@{}}
\caption{\textbf{Perplexity by task after MoE pretraining.} All three models retain eight attention KV banks. We compute domain and overall perplexities by averaging task NLLs before exponentiation (\Cref{app:moe-eval}).}\label{tab:marin-post-full}\\
\toprule
\tablehead{Benchmark} & \tablehead{$N$} & \tablehead{MoE} & \tablehead{\moeshared{}} & \tablehead{\method{}} \\
\midrule
\endfirsthead
\multicolumn{5}{@{}l}{\tablehead{Table~\ref{tab:marin-post-full} (continued)}}\\
\toprule
\tablehead{Benchmark} & \tablehead{$N$} & \tablehead{MoE} & \tablehead{\moeshared{}} & \tablehead{\method{}} \\
\midrule
\endhead
\bottomrule
\endfoot
\multicolumn{5}{@{}l}{\tablegroup{Knowledge recall and application}} \\*
WebQuestions & 2,032 & 29.06 & 28.60 & \textbf{28.10} \\
TriviaQA & 10,000 & 28.03 & \textbf{25.61} & 26.29 \\
Natural Questions & 3,610 & 31.96 & \textbf{30.70} & 32.83 \\
QA Wikidata & 10,000 & 6.57 & 6.42 & \textbf{5.91} \\
ARC-Easy & 2,376 & 10.65 & 9.70 & \textbf{8.81} \\
ARC-C & 1,172 & 14.74 & \textbf{13.44} & 14.02 \\
MMLU & 14,042 & 4.04 & \textbf{4.03} & 4.05 \\*
\tablegroup{Domain mean} & -- & 14.05 & 13.36 & \textbf{13.25} \\
\addlinespace[3pt]
\multicolumn{5}{@{}l}{\tablegroup{Contextual understanding}} \\*
SQuAD v2 & 5,928 & 3.54 & 3.11 & \textbf{2.76} \\
TyDiQA GoldP & 440 & 2.19 & 2.08 & \textbf{1.87} \\
CoQA & 7,983 & 5.31 & 4.73 & \textbf{4.61} \\
LAMBADA & 5,153 & 6.66 & 6.02 & \textbf{5.91} \\*
\tablegroup{Domain mean} & -- & 4.07 & 3.68 & \textbf{3.44} \\
\addlinespace[3pt]
\multicolumn{5}{@{}l}{\tablegroup{General reasoning and problem solving}} \\*
HellaSwag & 10,042 & 13.31 & 12.86 & \textbf{12.78} \\
Winogrande & 1,267 & 32.31 & 31.60 & \textbf{30.78} \\
CS Algorithms & 1,320 & \textbf{2.86} & 3.03 & 3.34 \\
BBH CoT & 6,511 & 61.00 & 61.81 & \textbf{53.58} \\*
\tablegroup{Domain mean} & -- & 16.55 & 16.61 & \textbf{16.29} \\
\addlinespace[3pt]
\multicolumn{5}{@{}l}{\tablegroup{Quantitative reasoning}} \\*
SVAMP & 300 & \textbf{12.04} & 12.19 & 12.39 \\
ASDiv & 2,305 & 8.88 & \textbf{8.00} & 8.73 \\
MAWPS & 1,772 & 7.37 & \textbf{6.92} & 7.49 \\
GSM8K & 1,319 & 3.09 & 2.97 & \textbf{2.96} \\
MATH & 5,000 & 3.11 & 3.01 & \textbf{3.00} \\
MATH500 & 500 & 3.09 & 2.99 & \textbf{2.98} \\
DROP & 9,535 & 9.05 & 8.18 & \textbf{7.87} \\*
\tablegroup{Domain mean} & -- & 5.77 & \textbf{5.48} & 5.58 \\*
\midrule
\tablegroup{22-task mean} & -- & 8.70 & 8.28 & \textbf{8.18} \\
\end{longtable}
\endgroup

\FloatBarrier

\subsection{Multiple-stream foresight}
\label{app:multiple-streams}

In the default model, we mix the candidate embeddings to produce a single forecast.
To give each candidate its own forecast, we also explore a multiple-stream variant that combines states after the foresight pass.

We select three candidate tokens $v_1,v_2,v_3$ using the vocabulary groups in \Cref{app:moe-setup}.
We run the shared backbone once per candidate and weight the resulting states by their normalized draft probabilities.
\begin{equation}
\begin{gathered}
u_t^{(i)}=F_\theta\!\left((W_a h_t)\odot\sigma(W_e E(v_i))\right),\qquad i=1,2,3,\\
u_t=\sum_{i=1}^{3}q_t(v_i)u_t^{(i)},\qquad
q_t(v_i)=\frac{p_t^{\mathrm{draft}}(v_i)}{\sum_{j=1}^{3}p_t^{\mathrm{draft}}(v_j)}.
\end{gathered}
\label{eq:multiple-streams}
\end{equation}
\sidefloat{table}{.57\linewidth}{\centering
\captionof{table}{\textbf{Soft-mixture and multiple-stream foresight in MoE.} Both models use after-refinement reuse and the same 47.9B-token training budget. The soft mixture combines 128 embeddings before one foresight pass; three streams combine candidate states after separate passes. Lower perplexity is better; block counts include the draft pass and refiner.}
\label{tab:moe-multiple-streams}
\small
\setlength{\tabcolsep}{8pt}
\begin{tabular}{@{}lrr@{}}
\toprule
\tablehead{Domain / resource} & \tablehead{Soft mixture} & \tablehead{Three streams} \\
\midrule
Knowledge & \textbf{13.25} & 13.39 \\
Contextual understanding & \textbf{3.44} & \textbf{3.44} \\
General reasoning & \textbf{16.29} & 16.81 \\
Quantitative reasoning & 5.58 & \textbf{5.46} \\
\midrule
22-task PPL & \textbf{8.18} & 8.20 \\
\midrule
Block applications & 19 & 35 \\
Persistent KV banks & 8 & 8 \\
\bottomrule
\end{tabular}
}
All three streams occupy the hypothetical position $t+1$ and independently read the same prefix KV.
We discard their temporary KV after each prediction.
We supervise the combined forecast $u_t$ with the foresight loss.
As in the default model, the refiner uses $u_t$ at the current step and again at the next step.

Both variants use the same initialization seed, data order, 47.9B-token budget and loss weights.
The single stream mixes 128 embeddings, while the three streams combine three forecasts.
Both models have 1.5923B parameters and retain eight attention KV banks.
The independent streams can be processed in parallel and use $8+3\times8+3=35$ block applications per prediction, compared with $8+8+3=19$ for the soft mixture.

Three streams lower perplexity in quantitative reasoning from 5.58 to 5.46 and match the soft mixture in contextual understanding.
The soft mixture performs better in knowledge and general reasoning, giving it a slight advantage overall (8.18 vs.\ 8.20).
\finishsidefloat

\FloatBarrier
\section{Ablation Details}
\label{app:small}

The three comparisons in \Cref{sec:analysis} use a 660M Transformer for input construction, a 246M dense model for auxiliary supervision and the MoE model in \Cref{app:moe-setup} for residual placement.

\subsection{Foresight input construction}
\label{app:input-construction}

Both variants pass contextual features from $h_t$ to the foresight pass.
One uses a linear projection of $h_t$. The other uses a soft draft to gate those features as in Eq.~\eqref{eq:foresight-input}.
The backbone, refiner and loss weights are the same in both models.

\sidefloat{table}{.57\linewidth}{\centering
\captionof{table}{\textbf{Foresight input construction.} A draft-conditioned input improves mean NLL and task accuracy over a linear projection after 7B training tokens. Both means weight the 20 evaluation tasks equally.}
\label{tab:input-construction}
\small
\setlength{\tabcolsep}{5pt}
\begin{tabular}{@{}lrrr@{}}
\toprule
\tablehead{Input} & \tablehead{Params. (M)} & \tablehead{NLL} $\downarrow$ & \tablehead{Acc. (\%)} $\uparrow$ \\
\midrule
Linear projection & 661.32 & 1.5466 & 28.65 \\
Draft-conditioned & 659.33 & \textbf{1.5288} & \textbf{32.39} \\
\bottomrule
\end{tabular}
}
Both models use a 20-layer backbone of width 1,408, with 11 attention heads and squared-ReLU feedforward layers of width 5,632, following \citet{schwethelm2026how}.
Each model repeats the draft pass, foresight pass and three-layer refinement three times.
We use the Llama-2 tokenizer with 32,001 active tokens.
We train each model for 7B FineWeb-Edu tokens \citep{penedo2024fineweb} using MuonH with BF16 computation, a global batch of 262,144 tokens, context length 2,048 and seed 42.
The draft-conditioned model mixes 128 candidate embeddings at temperature 1.
\finishsidefloat

Peak learning rates are $7.47\times10^{-3}$ for Muon-updated matrices, $0.2023$ for embeddings, $2.697\times10^{-3}$ for the output head, and $3.371\times10^{-3}$ for normalization and other parameters.
MuonH uses 0.95 for both momentum and second-moment decay. Adam updates use $\beta=(0.8,0.95)$ and $\epsilon=10^{-10}$.
We use zero weight decay and no warmup, and decay all learning rates linearly to 10\% of their peaks.
The draft and foresight losses each have weight 0.2.

We evaluate the final checkpoints with a 4,096-token context on 20 tasks.
These include TriviaQA, Natural Questions, WebQuestions, LAMBADA, TyDiQA GoldP, SQuAD v2, DROP, CoQA, SVAMP, ASDiv, MAWPS, induction, four variable-assignment tasks, Dyck languages, QA Wikidata, ARC-Easy and CS Algorithms.
We measure NLL on reference continuations and exact-answer accuracy under teacher forcing.
For ARC-Easy, we determine accuracy by ranking candidate answers by mean NLL.
We give each task equal weight in both averages.

Draft conditioning lowers mean NLL from 1.5466 to 1.5288 and raises mean accuracy by 3.74 percentage points (\Cref{tab:input-construction}).
The draft-conditioned model achieves these gains with about 2M fewer parameters.

\subsection{Auxiliary supervision}
\label{app:search}

The final next-token loss trains both backbone passes through the refiner.
To supervise the intermediate states directly, we apply the shared output head to $h_t$ for the draft loss and to $u_t$ for the foresight loss.
Their targets are $x_{t+1}$ and $x_{t+2}$, respectively.
Each is a cross-entropy averaged over its valid target positions, with foresight targets restricted to the same document and training window.
\Cref{sec:supervision-ablation} gives the three-term objective.
\Cref{tab:search} lists the weights and all eight task scores.

All three variants have hidden width 760 and eight layers in each HRM stack.
They run one cycle per pass and apply a three-layer refiner once, for 67 block applications and 35 persistent KV banks per prediction.
We train for one sampler epoch (14.9B input tokens, 114,274 updates) and evaluate the final \ac{EMA} weights on the HRM-Text Suite.

\begin{table}[!htbp]
\centering
\centering
\captionof{table}{\textbf{Auxiliary supervision at 246M.}
All variants retain the NTP loss and share the same architecture and training recipe.
The HRM-Text Suite mean covers eight tasks; scoring follows \Cref{app:benchmarks}.}
\label{tab:search}
\small
\setlength{\tabcolsep}{3pt}
\begin{tabular}{@{}lccc@{}}
\toprule
& \tablehead{\shortstack{No auxiliary\\loss}} & \tablehead{\shortstack{Foresight\\loss}} & \tablehead{\shortstack{Draft +\\foresight}} \\
\midrule
Draft weight $\lambda_{\mathrm{draft}}$ & 0 & 0 & 0.2 \\
Foresight weight $\lambda_{\mathrm{foresight}}$ & 0 & 0.2 & 0.2 \\
\midrule
GSM8K & 33.28 & \textbf{38.51} & 38.21 \\
MATH & 21.92 & \textbf{26.02} & 24.22 \\
DROP & 23.65 & 23.49 & \textbf{24.13} \\
MMLU & \textbf{32.14} & 30.27 & 26.88 \\
ARC-C & \textbf{30.20} & 27.90 & 23.63 \\
HellaSwag & \textbf{29.22} & 27.00 & 27.41 \\
Winogrande & 50.43 & \textbf{50.51} & 49.92 \\
BoolQ & 39.54 & 60.03 & \textbf{61.65} \\
\midrule
\rowcolor{laBlue}\tablegroup{HRM-Text Suite} & 32.55 & \textbf{35.47} & 34.51 \\
\bottomrule
\end{tabular}

\end{table}
Adding the foresight loss to NTP raises the HRM-Text Suite mean from 32.55 to 35.47 without changing the computation at inference.
BoolQ accounts for most of the gain, with further improvements on GSM8K and MATH.
Adding the draft loss improves BoolQ again but brings the mean down to 34.51.
We therefore use foresight as the only auxiliary target in the 1.2B model.

\paragraph{Refiner gate dynamics.}
\label{app:gates}

\begin{figure}[!htbp]
\centering
\input{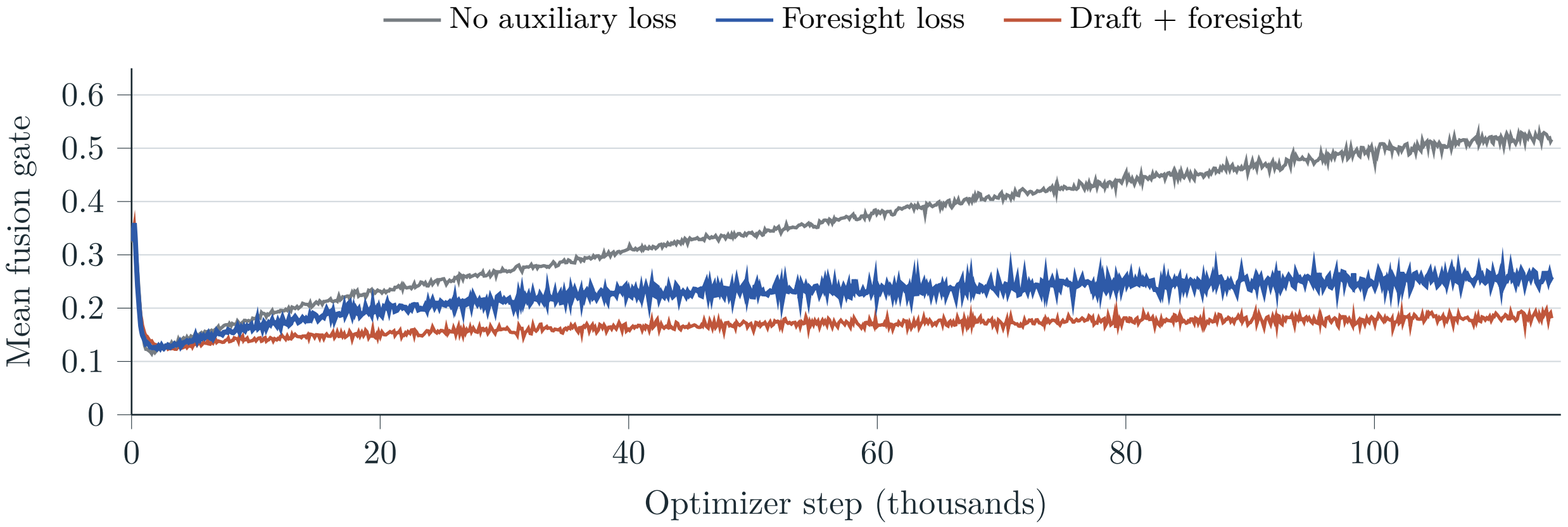}
\caption{\textbf{Refiner gate dynamics at 246M.} Mean gate coefficients during training under the three
auxiliary-supervision settings in \Cref{tab:search}. Curves show unsmoothed step-level means.}
\label{fig:gates}
\end{figure}

The gate coefficients in Eq.~\eqref{eq:gated-fusion} scale the projected foresight features before the refiner adds them to the draft state.
We average $G_t$ over hidden channels and valid positions (\Cref{fig:gates}).
With NTP alone, the mean continues to rise throughout training.
With foresight supervision, it levels off earlier and at a lower value.
The NTP-only model has the largest mean gate coefficient and the lowest HRM-Text Suite score.

\FloatBarrier

\subsection{Placement of the previous-state residual}
\label{app:reuse-placement}

\sidefloat[R]{table}{.49\linewidth}{\centering
\captionof{table}{\textbf{Residual placement in MoE.} Perplexity by domain when we reuse $u_{t-1}$ before fusion or after refinement. Lower is better.}
\label{tab:reuse-placement}
\small
\setlength{\tabcolsep}{8pt}
\begin{tabular}{@{}lrr@{}}
\toprule
\tablehead{Domain} & \tablehead{Before} & \tablehead{After} \\
\midrule
Knowledge & 13.36 & \textbf{13.25} \\
Contextual understanding & \textbf{3.39} & 3.44 \\
General reasoning & 17.33 & \textbf{16.29} \\
Quantitative reasoning & \textbf{5.52} & 5.58 \\
\midrule
22-task PPL & 8.24 & \textbf{8.18} \\
\bottomrule
\end{tabular}
}
Both variants compute $h_t$ and $u_t$ before using the previous forecast $u_{t-1}$.
In \emph{Before}, the residual combines $h_t$ with $u_{t-1}$ and $E(x_t)$. We then fuse the updated state with $u_t$ and refine it.
In \emph{After}, the residual updates $r_t$ just before the output head (Eq.~\eqref{eq:previous-state}).

We train both MoE models for 47.9B tokens with the recipe in \Cref{app:moe-setup}.
Both backpropagate through $u_{t-1}$ and use a width-192 SwiGLU residual with 1.03M parameters.
Changing its placement leaves the eight attention KV banks unchanged.
The largest difference is in general reasoning, where moving the residual after refinement lowers perplexity from 17.33 to 16.29 (\Cref{tab:reuse-placement}).
\finishsidefloat

\FloatBarrier
\section{Foresight State Analysis}
\label{app:diagnostics}

\subsection{Comparing predictions for the same target}
\label{app:readouts}

\paragraph{Validation data.}
We evaluate Qwen3.5-2B-Base and two \method{} checkpoints from the same SFT run (3B and 6B input tokens) on all 914 validation documents and 88 conversations.
For the MoE checkpoint trained on 47.9B tokens, we take 128 windows of 4,096 tokens from each of the six validation sources in \Cref{app:moe-eval}.
We use teacher forcing throughout.
We keep positions where \method{} can reuse the previous state and $x_{t+1}$ is a valid target for both the forecast at $t-1$ and the prediction at $t$.
This excludes 1,194 Qwen targets from the full validation split in \Cref{app:qwen-setup}.
We apply the same mask to all readouts in each study, including the original Qwen checkpoint.

\paragraph{Readouts.}
We apply the shared output head to each state and score the target over the full vocabulary, weighting each token equally.
\Cref{tab:forecast-readouts} compares the previous forecast $u_{t-1}$, the refined state $r_t$ and the final state $R(h_t,u_t,u_{t-1})$ (\Cref{sec:cycles}).
Only the latter two have seen the actual $x_t$.

\begin{table}[!htb]
\centering
\captionsetup{skip=4pt}
\caption{\textbf{Predicting the same token at different stages.}
The previous forecast predicts $x_{t+1}$ before the model sees $x_t$.
After observing $x_t$, we score the model before and after the residual update.
We report top-1 accuracy (\%) and NLL (nats per token).}
\label{tab:forecast-readouts}
\small
\begin{tabular*}{\linewidth}{@{\extracolsep{\fill}}lrrrrrrrr@{}}
\toprule
& & & \multicolumn{2}{c}{Previous forecast} & \multicolumn{2}{c}{Before reuse} & \multicolumn{2}{c}{Final prediction}\\
\cmidrule(lr){4-5}\cmidrule(lr){6-7}\cmidrule(l){8-9}
Model & Training tokens & Targets & Acc. & NLL & Acc. & NLL & Acc. & NLL\\
\midrule
Qwen & 3B & 2,322,697 & 59.72 & 2.110 & 71.20 & 1.311 & 71.35 & 1.283 \\
Qwen & 6B & 2,322,697 & 60.46 & 2.068 & 71.60 & 1.300 & 71.90 & 1.254 \\
MoE & 47.9B & 3,136,432 & 42.47 & 3.236 & 55.21 & 2.232 & 57.86 & 2.016 \\

\bottomrule
\end{tabular*}
\end{table}

\paragraph{Draft predictions.}
Of the 1,654,368 targets that Qwen3.5-2B-Base predicts correctly, the draft gets 95.24\% right halfway through SFT and 95.90\% at the end.
The draft after SFT and the pretrained model have similar top-1 accuracy (71.56\% and 71.23\%), but the draft distribution is more diffuse.
Its next-token NLL is 2.50 nats, compared with 1.26 for the pretrained model.
Mean draft entropy over the full vocabulary falls from 7.79 nats at the midpoint to 7.55 at the end of SFT. The pretrained model's entropy is 1.24 nats.

The foresight pass uses only the 128 selected candidates.
After renormalization, their weights have a mean entropy of 1.92 nats in Qwen and 2.28 in MoE.
At the final checkpoints, the target appears among the candidates at 2,168,850 positions (93.38\%) in Qwen and 1,328,749 (42.36\%) in MoE.
In MoE it ranks first at only 469 positions.

\paragraph{Corrections.}
We count a correction when $r_t$ predicts the wrong token and the final prediction is correct.
We group errors by whether $u_{t-1}$ ranked the target first.
\Cref{fig:forecast-effects}a divides each group's corrections by its errors, while \Cref{sec:corrections} also reports each group's share of all corrections.
After Qwen SFT, the previous forecast is correct on 36,304 of the 659,559 errors at $r_t$.
The residual update corrects 9,167 of those errors and 20,340 of the remaining 623,255.
It also turns 22,720 correct predictions into errors, leaving a net gain of 6,787 correct predictions.
Positions where $r_t$ and $u_{t-1}$ both miss the target account for 20,340 of 29,507 corrections in Qwen and 64,673 of 141,205 in MoE.

\subsection{Intervening on the soft draft}
\label{app:draft-tests}

\paragraph{Two prediction targets.}
We change the draft embedding $e_t$ at one position and recompute the foresight pass and refinement.
The draft state $h_t$, prefix memory and previous forecast $u_{t-1}$ remain unchanged.
We score the current prediction on $x_{t+1}$ and the forecast from $u_t$ on $x_{t+2}$.
We require both targets to lie in the same document and supervised span.
This leaves 2,321,503 positions across all Qwen records and 685,304 positions in 28 windows per MoE source.
All draft interventions use the final checkpoints.

\paragraph{Candidate count.}
We renormalize the top $K$ probabilities (\Cref{tab:draft-losses}).
For forecast NLL $L_K$, \Cref{fig:draft-use}a plots $(L_1-L_K)/(L_1-L_{128})$ for each model.
Since $K=1$ gives the top token unit weight, we also test that token alone at its original weight.

\begin{table}[!htb]
\centering
\captionsetup{skip=4pt}
\caption{\textbf{Changing the number of draft candidates at inference.}
Each entry is the change in NLL ($10^{-3}$ nats per token) from the original 128-candidate mixture.
The current prediction targets $x_{t+1}$ and the forecast targets $x_{t+2}$.
The last row removes the alternatives but preserves the first candidate's weight.}
\label{tab:draft-losses}
\small
\begin{tabular*}{.91\linewidth}{@{\extracolsep{\fill}}lrrrr@{}}
\toprule
& \multicolumn{2}{c}{Qwen SFT} & \multicolumn{2}{c}{MoE pretraining}\\
\cmidrule(lr){2-3}\cmidrule(l){4-5}
Draft & Current & Forecast & Current & Forecast \\
\midrule
$K=1$ & $6.120$ & $75.478$ & $0.367$ & $3.825$ \\
$K=2$ & $2.189$ & $22.356$ & $0.329$ & $3.271$ \\
$K=4$ & $0.847$ & $7.952$ & $0.275$ & $2.588$ \\
$K=8$ & $0.380$ & $3.118$ & $0.237$ & $1.983$ \\
$K=16$ & $0.164$ & $1.186$ & $0.161$ & $1.392$ \\
$K=32$ & $0.044$ & $0.318$ & $0.077$ & $0.766$ \\
$K=64$ & $-0.014$ & $-0.027$ & $0.018$ & $0.250$ \\
First, original weight & $2.325$ & $19.933$ & $0.054$ & $0.768$ \\

\bottomrule
\end{tabular*}
\end{table}

\paragraph{Coverage and weight.}
On the validation samples in \Cref{app:readouts}, the target receives a mean weight of 51.53\% in Qwen and 0.11\% in MoE, counting zero when it falls outside the top 128.
Even when the MoE draft includes the target, its mean weight is only 0.26\%.
We therefore test token identities and weights separately (\Cref{tab:draft-swaps}).

\paragraph{Candidate exchanges.}
We write $e_t=\alpha_t E(v_1)+(1-\alpha_t)m_t$, where $\alpha_t$ is the top token's weight and $m_t$ the normalized mixture of the other 127 embeddings.
Across documents or conversations, we match positions on $x_t$, top token $v_1$ and source or format, favoring similar predictive entropy at $r_t$.
In MoE we restrict swaps to the 93.5\% of positions with the same top token.
We match 359,414 positions in Qwen and 343,642 in MoE.

We swap $\alpha_t$ or $m_t$, leaving the other unchanged.
Within $m_t$, we also exchange tokens at each rank while keeping the weights fixed, or exchange weights while keeping the tokens fixed.
We score both directions of each swap.

\begin{table}[!htb]
\centering
\captionsetup{skip=4pt}
\caption{\textbf{Swapping draft components between matched contexts.}
Changes in forecast NLL for $x_{t+2}$ are relative to the original draft ($10^{-3}$ nats per token).
We swap tokens or weights within ranks 2--128, then test the top weight $\alpha_t$ and the full mixture $m_t$ separately. Intervals use the paired bootstrap.}
\label{tab:draft-swaps}
\small
\begin{tabular*}{.91\linewidth}{@{\extracolsep{\fill}}lrrrr@{}}
\toprule
& \multicolumn{2}{c}{Qwen SFT} & \multicolumn{2}{c}{MoE pretraining}\\
\cmidrule(lr){2-3}\cmidrule(l){4-5}
Component exchanged & $\Delta$NLL & 95\% interval & $\Delta$NLL & 95\% interval \\
\midrule
Alternative tokens & $12.685$ & $[11.542, 13.798]$ & $0.128$ & $[0.066, 0.190]$ \\
Relative weights & $2.178$ & $[1.903, 2.470]$ & $0.025$ & $[-0.013, 0.068]$ \\
\midrule
Top token's weight & $13.568$ & $[12.467, 14.772]$ & $1.111$ & $[0.838, 1.384]$ \\
All 127 alternatives & $12.891$ & $[11.713, 14.038]$ & $0.129$ & $[0.054, 0.204]$ \\

\bottomrule
\end{tabular*}
\end{table}

In Qwen, exchanging the full mixture $m_t$ has about the same effect as exchanging $\alpha_t$.
Within $m_t$, the increase in forecast NLL is $0.01051$ nats larger for token swaps than for weight swaps (paired 95\% interval $[0.00946,0.01153]$).
In MoE, swapping $\alpha_t$ raises forecast NLL by $0.00098$ nats more than swapping $m_t$ ($[0.00074,0.00122]$).
These swaps reflect differences between matched prefixes. \Cref{app:draft-reuse} examines substitutions of similar magnitude.

\subsection{Exchanging foresight states}
\label{app:swaps}

\paragraph{Matching contexts.}
We pair positions from different records or documents that share the same $x_t$ and the same text format or MoE source.
Within each block we prefer pairs with similar predictive entropy at $r_t$.
Both Qwen checkpoints use the same pairs, based on their average within-block entropy ranks.
Each position serves as both donor and recipient.
We use target identities only for scoring.
The matched samples contain 1,199,880 positions in Qwen and 1,934,680 in MoE (\Cref{tab:state-swaps}).

\paragraph{Local interventions.}
We use activation patching \citep{zhang2024patching} to exchange forecasts.
For a pair $(t,s)$, we replace $u_t$ with $u_s$ before the fusion gate and rerun the refiner, or replace $u_{t-1}$ with $u_{s-1}$ only in the final residual.
The joint exchange draws both states from the same donor.
The recipient keeps its draft, observed token embedding, prefix memory and refinement history.
Each swap affects only the prediction under study.
Its effect can reflect both the information in the forecast and how well that forecast fits the receiving context.

\begin{table}[!htb]
\centering
\captionsetup{skip=4pt}
\caption{\textbf{Exchanging forecasts between contexts.}
We report top-1 accuracy (\%) and NLL (nats per token) on the same matched positions within each study.
\emph{Zero previous} keeps the residual update with $u_{t-1}=0$. \emph{Before reuse} omits the entire update.}
\label{tab:state-swaps}
\small
\begin{tabular*}{\linewidth}{@{\extracolsep{\fill}}lrrrrrr@{}}
\toprule
& \multicolumn{2}{c}{Qwen (3B tokens)} & \multicolumn{2}{c}{Qwen (6B tokens)} & \multicolumn{2}{c}{MoE (47.9B tokens)}\\
\cmidrule(lr){2-3}\cmidrule(lr){4-5}\cmidrule(l){6-7}
Condition & Acc. & NLL & Acc. & NLL & Acc. & NLL\\
\midrule
Original & 70.720 & 1.28567 & 71.281 & 1.25525 & 54.045 & 2.22652 \\
Swap current & 70.638 & 1.29006 & 71.188 & 1.25991 & 39.822 & 3.53722 \\
Swap previous & 70.697 & 1.28960 & 71.227 & 1.26276 & 53.175 & 2.27994 \\
Swap both & 70.606 & 1.29439 & 71.119 & 1.26724 & 34.774 & 3.94520 \\
Zero previous & 70.707 & 1.29133 & 71.255 & 1.26399 & 53.449 & 2.26978 \\
Before reuse & 70.603 & 1.30701 & 71.056 & 1.29167 & 51.487 & 2.44674 \\

\bottomrule
\end{tabular*}
\end{table}

\paragraph{Corrections on matched positions.}
We group errors using the recipient's original predictions.
At the end of SFT, Qwen makes 18,717 errors at $r_t$ for which the previous forecast was correct.
Swapping that forecast reduces corrections from 4,701 to 4,142.
On the 328,572 positions where both predictions were wrong, corrections fall from 9,237 to 8,416.
The swap also reduces the number of correct predictions that become errors from 11,247 to 10,509.

\paragraph{Paired comparisons.}
We resample blocks within format or source 10,000 times, using common draws across conditions and Qwen checkpoints.
We keep pairs together and merge MoE blocks sharing a document, leaving 36 Qwen and 76 MoE blocks.
We report pointwise 95\% bootstrap percentile intervals with model weights fixed.
From the midpoint to the end of Qwen SFT, the accuracy drop from swapping the previous forecast increases by 0.030 percentage points [0.013, 0.046].
We compute the interaction in \Cref{fig:forecast-effects} from unrounded accuracy drops by subtracting the two individual drops from the joint drop.
It is 4.18 points [4.06, 4.29] in MoE and 0.016 points [0.001, 0.033] at the end of Qwen SFT, where the corresponding NLL contrast is $-0.00018$ nats [$-0.00041$, $0.00004$].
We interpret effects within each model given the different backbones, tokenizers and validation data.

\subsection{Tracing draft information through reuse}
\label{app:draft-reuse}

\paragraph{Holding the observed continuation fixed.}
Swapping an entire forecast changes information about both the observed prefix and the soft draft.
To isolate the draft's contribution, we vary $e_t$ while keeping $h_t$ and the prefix memory fixed.
The forecast at $t$ and the final prediction at $t+1$ both target $x_{t+2}$.
Only the latter has seen $x_{t+1}$.
We insert the recomputed $u_t$ only in the residual update at $t+1$ in Eq.~\eqref{eq:previous-state}, leaving $r_{t+1}$ and $E(x_{t+1})$ unchanged.
The first five rows of \Cref{tab:draft-contrasts} show how the interventions in \Cref{app:draft-tests} affect this later prediction.

\paragraph{The weight of the first candidate.}
Changing $K$ from 128 to 1 raises NLL after reuse by $0.000082$ nats in Qwen and $0.000186$ in MoE.
Keeping the first embedding at its original weight reduces these differences to $0.000001$ and $0.000009$ nats.
Neither model shows a clear change in top-1 accuracy at this step.
In Qwen, the alternatives matter most before the model observes $x_{t+1}$.
At the original top weight, removing the alternatives raises NLL by $0.0023$ nats when choosing $x_{t+1}$ (\Cref{tab:draft-losses}) and by only $0.000001$ nats when reusing the forecast to predict $x_{t+2}$.

In MoE, exchanging the first weight has a larger effect on NLL than exchanging $m_t$.
Excluding FineMath reduces the gap from $0.000074$ to $0.000023$ nats, with the latter interval spanning zero.

\paragraph{Lexical substitutions.}
Changing the token at a given rank alters both its meaning and the embedding supplied to the model.
In Qwen, we replace the highest-ranked eligible English noun or verb in slots 2--8 with either a similar word or an unrelated one.
We keep its weight and all other candidates fixed.
Similar words share a first WordNet sense \citep{fellbaum1998wordnet} or score at least 8.5 on SimLex-999 \citep{hill2015simlex}.
Both substitutes must fit in a single token and match in part of speech and case.
We allow differences of at most two letters in length and 0.5 Zipf units in frequency, giving 163,333 comparisons.
For 87,277 of these, we also match the replacement embedding norm and the magnitudes of the changes to $e_t$, $W_e e_t$ and $a_t$ within 7.5\% of their pairwise means.
This stricter comparison covers 762 distinct words in 957 validation records.

\begin{table}[!htb]
\centering
\captionsetup{skip=4pt}
\caption{\textbf{Draft interventions before and after observing $x_{t+1}$.}
All comparisons score $x_{t+2}$.
The first five rows give differences in NLL after reuse (first edit minus second).
The last three compare unrelated and similar substitutes (unrelated minus similar).
Units are $10^{-3}$ nats per token and intervals use a Bonferroni correction for eight planned tests.}
\label{tab:draft-contrasts}
\small
\begin{tabular*}{\linewidth}{@{\extracolsep{\fill}}llrr@{}}
\toprule
\tablehead{Model} & \tablehead{Comparison} & \tablehead{$\Delta$NLL} & \tablehead{99.375\% interval}\\
\midrule
Qwen & $K=1$ vs. $128$ & $0.082$ & $[0.044, 0.124]$ \\
Qwen & Token vs. weight swap & $0.011$ & $[-0.068, 0.097]$ \\
MoE & $K=1$ vs. $128$ & $0.186$ & $[0.111, 0.280]$ \\
MoE & Token vs. weight swap & $-0.015$ & $[-0.054, 0.007]$ \\
MoE & First weight vs. alternatives & $0.074$ & $[0.011, 0.178]$ \\
\midrule
Qwen & Forecast, lexical match & $0.219$ & $[-0.053, 0.505]$ \\
Qwen & Forecast, strict match & $0.304$ & $[-0.013, 0.610]$ \\
Qwen & After reuse, strict match & $0.028$ & $[-0.133, 0.204]$ \\

\bottomrule
\end{tabular*}
\end{table}

Under the stricter matching criteria, similar words preserve the original forecast distribution slightly better.
Mean KL divergence from the original forecast is $0.00110$ nats for similar words and $0.00119$ for unrelated words.
For the observed token $x_{t+2}$, however, similar words show no clear NLL advantage either in the forecast or after reuse (\Cref{tab:draft-contrasts}).

\paragraph{Uncertainty.}
For the draft interventions we resample 44 Qwen blocks or 35 MoE blocks within format or source, keeping paired positions together across 10,000 draws.
We use pointwise 95\% intervals for the swaps in \Cref{tab:draft-swaps} and adjust for the eight comparisons in \Cref{tab:draft-contrasts}.
Resampling both source words and record blocks gives a 95\% interval of $[0.000029,0.000154]$ nats for the forecast KL difference and $[-0.000112,0.000708]$ for the NLL difference.

\end{document}